\pdfoutput=1
\documentclass[10pt,twocolumn,letterpaper]{article}

\usepackage[pagenumbers]{cvpr}

\usepackage[T1]{fontenc}
\usepackage{microtype}
\usepackage{pifont}
\usepackage{colortbl}
\usepackage{multirow}
\usepackage{makecell}
\usepackage{hhline}

\makeatletter
\renewcommand\paragraph{\@startsection{paragraph}{4}{\z@}{.25em \@plus .1em \@minus .05em}{-1em}{\normalfont\normalsize\bfseries}}
\makeatother

\definecolor{hdgray}{gray}{0.90}
\definecolor{gaingreen}{RGB}{57,181,74}

\newcommand{\cmark}{\ding{51}}
\newcommand{\ours}{FunFrame\xspace}
\newcommand{\hdr}{\rowcolor{hdgray}}
\newcommand{\msd}[2]{#1${}_{\textcolor{gray}{\pm#2}}$}
\newcommand{\rolebox}[1]{\textcolor[HTML]{#1}{\setlength{\fboxsep}{0pt}\setlength{\fboxrule}{0.7pt}\fbox{\rule{0pt}{1.25ex}\rule{1.25ex}{0pt}}}}

\definecolor{cvprblue}{rgb}{0.21,0.49,0.74}
\usepackage[pagebackref,breaklinks,colorlinks,allcolors=cvprblue]{hyperref}
\hypersetup{pdftitle={FunFrame: Function-Centric Role Frames for Embodied Interaction},pdfauthor={Haochen Shi, Jiaming Lei, Lin Li, Xinhao Cai, Lukai Li, Kwunhang Wong, Song Jin, Han-Jia Ye, Long Chen}}

\def\confName{CVPR}
\def\confYear{2027}

\title{\raisebox{-0.4em}{\includegraphics[height=1.6em]{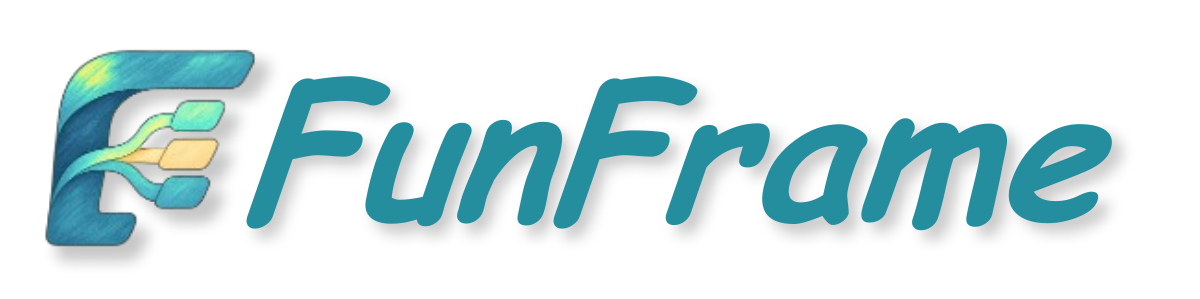}}: Function-Centric Role Frames for Embodied Interaction}

\author{
Haochen Shi$^{1,3}$, Jiaming Lei$^{4}$, Lin Li$^{1,2,*}$, Xinhao Cai$^{1,2}$, Lukai Li$^{1}$, \\
Kwunhang Wong$^{1}$, Song Jin$^{4}$, Han-Jia Ye$^{5}$, Long Chen$^{2}$ \\[3pt]
{\small $^{1}$ACCESS -- AI Chip Center for Emerging Smart Systems \quad $^{2}$The Hong Kong University of Science and Technology} \\
{\small $^{3}$Hong Kong Polytechnic University \quad $^{4}$Zhejiang University \quad $^{5}$Nanjing University}
}

\begin{document}
\makeatletter
\g@addto@macro\@maketitle{\vspace*{-24pt}
\centering
\includegraphics[width=0.95\textwidth]{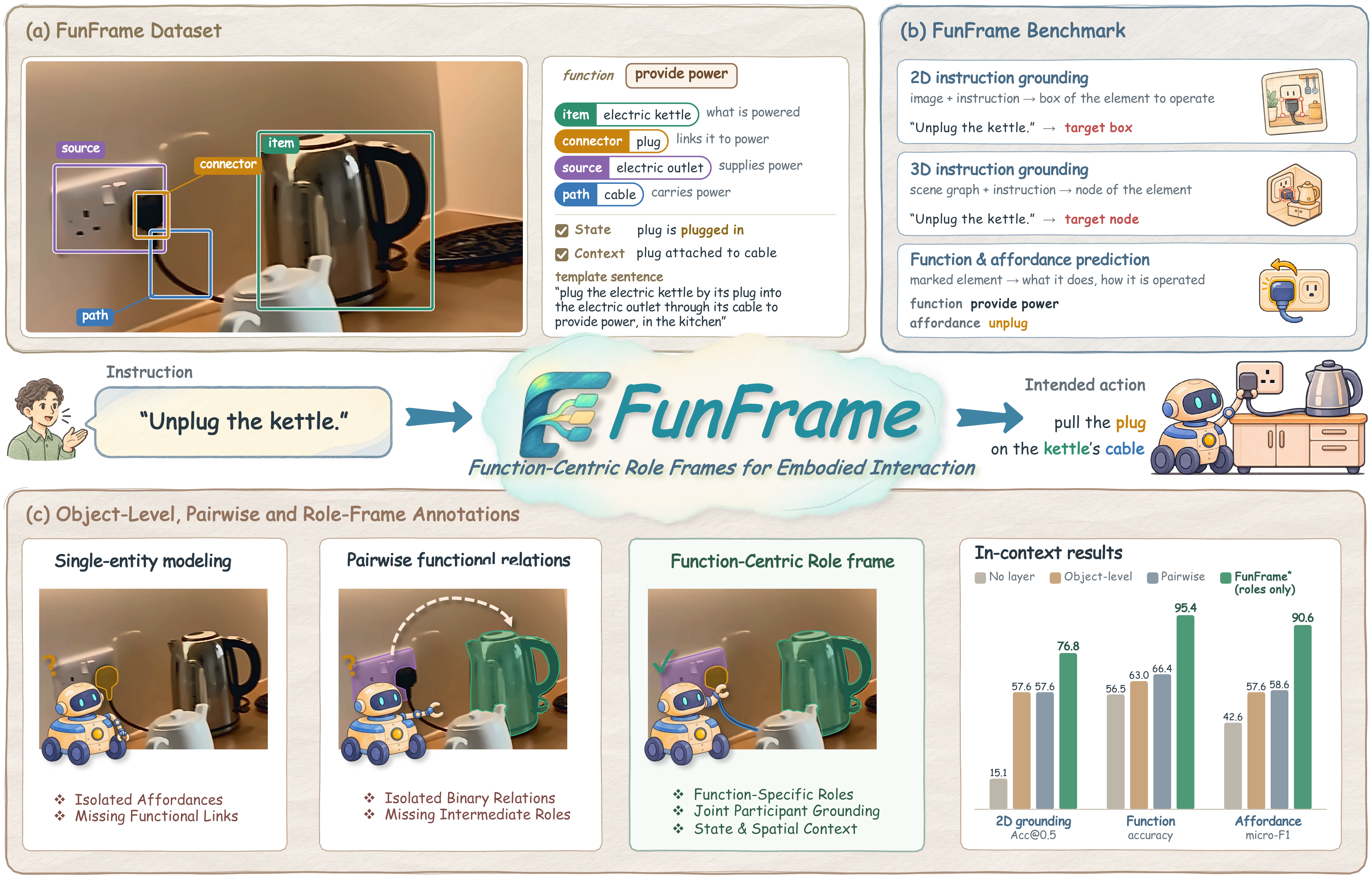}\vspace{-3pt}
\captionsetup{hypcap=false}
\captionof{figure}{\textbf{Overview of \ours.} (a) \textbf{FunFrame Dataset.} A \emph{provide power} role frame assigns the kettle, plug, outlet, and cable to function-specific semantic roles, with visual grounding and auxiliary State and Context annotations. (b) \textbf{Benchmark Tasks.} Four tasks: 2D and 3D instruction grounding, function prediction, and affordance prediction. (c) \textbf{Annotation Comparison.} Participant representation and visual grounding of object-level affordances, pairwise functional relations, and multi-role frames, with in-context evaluation results; as in Table~\ref{tab:core-label-incontext}, FunFrame$^{*}$ uses semantic roles only, without State and Context.}
\label{fig:teaser}
\vspace{3pt}
}
\makeatother
\maketitle
{\renewcommand\thefootnote{}\footnotetext{$^{*}$Corresponding author.}}
\begin{abstract}
Functional scene understanding is essential for embodied robots to follow task instructions and identify the physical components required to accomplish intended interactions. Nevertheless, existing \textit{object-level} affordance annotations and \textit{pairwise} functional relations fail to capture all participating entities and their distinct functional roles. Consequently, they struggle to ground instructions that refer to one object but require manipulating another component. To bridge this gap, we introduce \textbf{\ours}, a function-centric benchmark for embodied interaction in 3D scenes, built upon a novel \textbf{multi-role frame} representation that grounds participating entities in function-specific semantic roles. Optional State and Context annotations further capture participant states and spatial relationships. To construct the benchmark, we extend existing functional scene resources through multi-agent-assisted annotation with human-in-the-loop review, yielding 3,326 role frames across 535 indoor scenes and covering 31 function templates and nine semantic roles. For comprehensive evaluation, we establish four benchmark tasks spanning 2D and 3D instruction grounding, function prediction, and affordance prediction, and compare object-level, pairwise, and role-frame annotations across supervised fine-tuning, reinforcement learning, and frozen-model inference. Real-robot experiments further validate FunFrame for instruction-guided localization of functional components. We believe \ours paves the way for function-centric scene understanding and more precise embodied interaction.
\end{abstract}

\section{Introduction}
\label{sec:intro}

Functional 3D scene understanding aims to characterize the interaction affordances of scene elements and their functional relationships, enabling reasoning about how physical interactions achieve intended effects in 3D environments~\cite{delitzas2024scenefun3d,zhang2025openfungraph}. It is essential for embodied robots to interpret human intentions and ground task instructions in actionable interactions with surrounding objects~\cite{ahn2022saycan,driess2023palme,huang2023voxposer,rana2023sayplan}.
Consider a kitchen where a kettle, microwave, and dishwasher share a power strip. When asked to \emph{``unplug only the kettle while keeping the others powered''}, a robot faces a seemingly simple yet challenging task. Recognizing the kettle is straightforward, but determining which plug to remove is not. The robot must trace the kettle's cable to its plug and disconnect it.

Recent studies have advanced functional 3D scene understanding through two prevailing representation paradigms. \textbf{\emph{Single-entity modeling}} describes individual objects or their interactive parts through fine-grained part hierarchies~\cite{mo2019partnet}, affordance regions~\cite{deng2021affordancenet}, or articulated assets with kinematic annotations~\cite{xiang2020sapien}. For instance, SceneFun3D identifies a cabinet handle as a pullable component and specifies the motion parameters~\cite{delitzas2024scenefun3d}. \textbf{\emph{Pairwise functional relation modeling}} extends functional descriptions from individual elements to binary relationships between entities. Following the pairwise organization of visual relationships~\cite{lu2016vrd,krishna2017visualgenome} and 3D scene graphs~\cite{wald2020ssg,koch2024open3dsg}, OpenFunGraph represents functional interactions as directed edges connecting an interactive element to the object it affects~\cite{zhang2025openfungraph}; \eg, OpenFunGraph links a cabinet handle directly to its cabinet, whereas hierarchical functional graphs~\cite{hu2026hierarchical} retain directed pairwise edges but insert a functional carrier, such as the drawer, between them.

Despite growing interest in functional 3D scene understanding, existing efforts still describe physical interactions mainly at the level of \textit{individual elements}~\cite{delitzas2024scenefun3d} or \textit{isolated entity pairs}~\cite{zhang2025openfungraph,hu2026hierarchical}. Their representations remain limited in two respects. \textbf{First,} object-level affordance annotations characterize how an interactive element can be manipulated, but do not explicitly associate it with the other entities involved in the same operation~\cite{delitzas2024scenefun3d}. For example, labeling a plug with the affordance \texttt{unplug} does not indicate which appliance it disconnects. \textbf{Second,} pairwise functional relations further establish associations between interactive elements and affected objects, but leave additional participants and their distinct functional roles unspecified~\cite{zhang2025openfungraph}. For instance, a power-supply relation between an outlet and a kettle (\cf~Figure~\ref{fig:teaser}c) does not explicitly identify the plug as the \texttt{connector} and the cable as the \texttt{path}. As a consequence, given an instruction such as \emph{``Unplug the kettle.''}, a robot must associate the named appliance with its corresponding plug rather than simply locate the kettle or an unpluggable element. Indeed, 68.5\% of core frames in our re-annotation of the released OpenFunGraph relations contain at least three semantic roles with resolved visibility (Appendix~\ref{sec:dataset-details}), highlighting the prevalence of such multi-participant interactions. These limitations motivate a fundamental question: \textit{Can we represent a physical interaction as a unified, function-centric frame that explicitly associates each participant with its functional contribution?}

To this end, we introduce \textbf{\ours}, a function-centric benchmark for embodied interaction in 3D scenes, built upon a novel \textbf{\emph{multi-role frame representation}}. Drawing on frame semantics~\cite{baker1998framenet} and visual situation recognition~\cite{yatskar2016situation,pratt2020swig}, we define a function-specific role template that specifies the semantic roles required by each operation. A role frame then instantiates this template with entities from a 3D scene, explicitly associating each participant with its functional contribution. A case in point is the function \textit{provide power}, which involves an electric kettle as the \texttt{item}, a plug as a \texttt{connector}, an electric outlet as a \texttt{source}, and a cable as a \texttt{path} (\cf~Figure~\ref{fig:teaser}a). Given the instruction \emph{``Unplug the kettle.''}, the role frame associates the named appliance with its corresponding plug via the cable, identifying the actual component to be operated. Each visible participant is further localized by a bounding box in the reference images. Beyond this core representation, \ours also provides two \textbf{\textit{optional auxiliary components}} for embodied interaction. \textbf{\emph{State}} records manipulation-related properties and current participant conditions, while \textbf{\emph{Context}} captures spatial and structural relationships, including attachment and the relative positions of interactive controls. Both can be selectively incorporated into downstream tasks requiring additional information for interaction execution and target disambiguation.

To construct \ours, we build on existing functional scene resources, \eg, SceneFun3D~\cite{delitzas2024scenefun3d} and OpenFunGraph~\cite{zhang2025openfungraph}. Specifically, we re-annotate the released OpenFunGraph relations to establish a core collection, retaining their pairwise counterparts for comparison, and incorporate additional functional annotations from indoor 3D scenes to broaden the coverage of functional interactions. We adopt a \textbf{\emph{multi-agent annotation process with human-in-the-loop review}}, in which human annotators perform role assignment, visual grounding, and contextual annotation, while multiple LLM-based agents iteratively inspect the annotations and propose corrections for human review.

To evaluate functional scene representations for embodied interaction, we establish four benchmark tasks: \emph{2D instruction grounding}, \emph{3D instruction grounding}, \emph{function prediction}, and \emph{affordance prediction}. The grounding tasks identify the element specified by an instruction in an image or scene graph, while the prediction tasks assess its function and manipulation affordances. We compare a no-annotation baseline with object-level affordances, pairwise functional relations, and FunFrame role frames to examine the impact of annotation structures on these tasks. Furthermore, real-robot experiments evaluate instruction-guided localization of functional components in physical environments.

In summary, our contributions are as follows:
\begin{enumerate}
    \item We introduce \ours, a function-centric role-frame dataset comprising 3,326 frames across 535 scenes, constructed through multi-agent-assisted annotation with human-in-the-loop review.

    \item We establish four benchmark tasks for embodied interaction, covering 2D and 3D instruction grounding, function prediction, and affordance prediction.

    \item We demonstrate the effectiveness of \ours through supervised fine-tuning, in-context evaluation, and real-robot experiments on functional component localization.
\end{enumerate}

\section{Related Work}
\label{sec:related}

\noindent\textbf{Functional Scene Understanding.}
Functional scene understanding builds on resources that describe how scene entities are operated. Single-entity modeling has progressed from part~\cite{mo2019partnet,geng2023gapartnet}, affordance~\cite{deng2021affordancenet,li2024laso}, and articulation~\cite{xiang2020sapien} annotations on individual objects to SceneFun3D~\cite{delitzas2024scenefun3d}, which annotates interactive elements in real indoor scans with affordances, motion parameters, and task descriptions. Pairwise functional relation modeling follows the subject--predicate--object structure of visual relationship detection~\cite{lu2016vrd,krishna2017visualgenome,xu2017sgg,tang2020unbiased} and 3D scene graphs~\cite{armeni20193dsg,wald2020ssg,wu2021scenegraphfusion,gu2024conceptgraphs,koch2024open3dsg}. OpenFunGraph~\cite{zhang2025openfungraph} links interactive elements to the objects they affect, and hierarchical functional graphs~\cite{hu2026hierarchical} add intermediate parts and multi-level relations. Yet both paradigms describe single entities or entity pairs and do not organize the entities of one interaction into semantic roles (\cf~Appendix~\ref{sec:dataset-details}). Moreover, 3D visual grounding benchmarks~\cite{chen2020scanrefer,achlioptas2020referit3d,zhang2023multi3drefer,jia2024sceneverse} localize the named object, whereas a functional instruction such as \emph{``unplug the kettle''} names one object but requires operating another~\cite{corsetti2025fun3du,wang2025affordbot}. To address this, \ours introduces a role-frame representation that organizes interaction participants into function-specific semantic roles and records their visual grounding, manipulation attributes, current states and spatial context.

\noindent\textbf{Semantic Roles.}
Semantic roles specify how participants contribute to an event~\cite{gildea2002automatic,palmer2005propbank,yang2016grounded}. FrameNet~\cite{baker1998framenet} defines semantic frames whose frame elements name the participants of a situation. Situation recognition~\cite{yatskar2016situation} brings FrameNet-style roles to images, predicting the depicted activity and the entity that fills each role. Grounded situation recognition on SWiG~\cite{pratt2020swig,cho2022coformer} further localizes these role fillers with bounding boxes. Relation-R1~\cite{li2026relationr1} handles such multi-role frames together with pairwise relations in a multimodal large language model. Nonetheless, these visual frames are verb-specific and describe the depicted activity, whereas embodied interaction concerns the functions a scene element offers, whether or not it is in use. \ours therefore defines function-specific role templates for embodied interaction and instantiates their semantic roles with 3D scene entities, capturing each participant's functional contribution.

\section{FunFrame}
\label{sec:benchmark}

\ours builds on a \textit{role-frame representation} that organizes the participants of a physical interaction into function-specific semantic roles. Each role frame captures the functional contributions of participating entities and their visual grounding. To support more demanding embodied interactions, each frame may include two auxiliary annotation components, \emph{State} and \emph{Context}, which describe manipulation-related properties, participant conditions, and spatial and structural relationships. We construct role frames from existing functional scene resources via multi-agent-assisted annotation with human-in-the-loop review\footnote{Construction details are provided in Appendix~\ref{sec:dataset-details}.}.

We first detail the role-frame representation in \S\ref{sec:frames}, followed by dataset construction and statistics (\S\ref{sec:construction} and \S\ref{sec:statistics}), and finally introduce the benchmark tasks in \S\ref{sec:task}.

\subsection{Function-Centric Role Frames}
\label{sec:frames}

\begin{figure}[!htbp]
\centering
\includegraphics[width=\columnwidth]{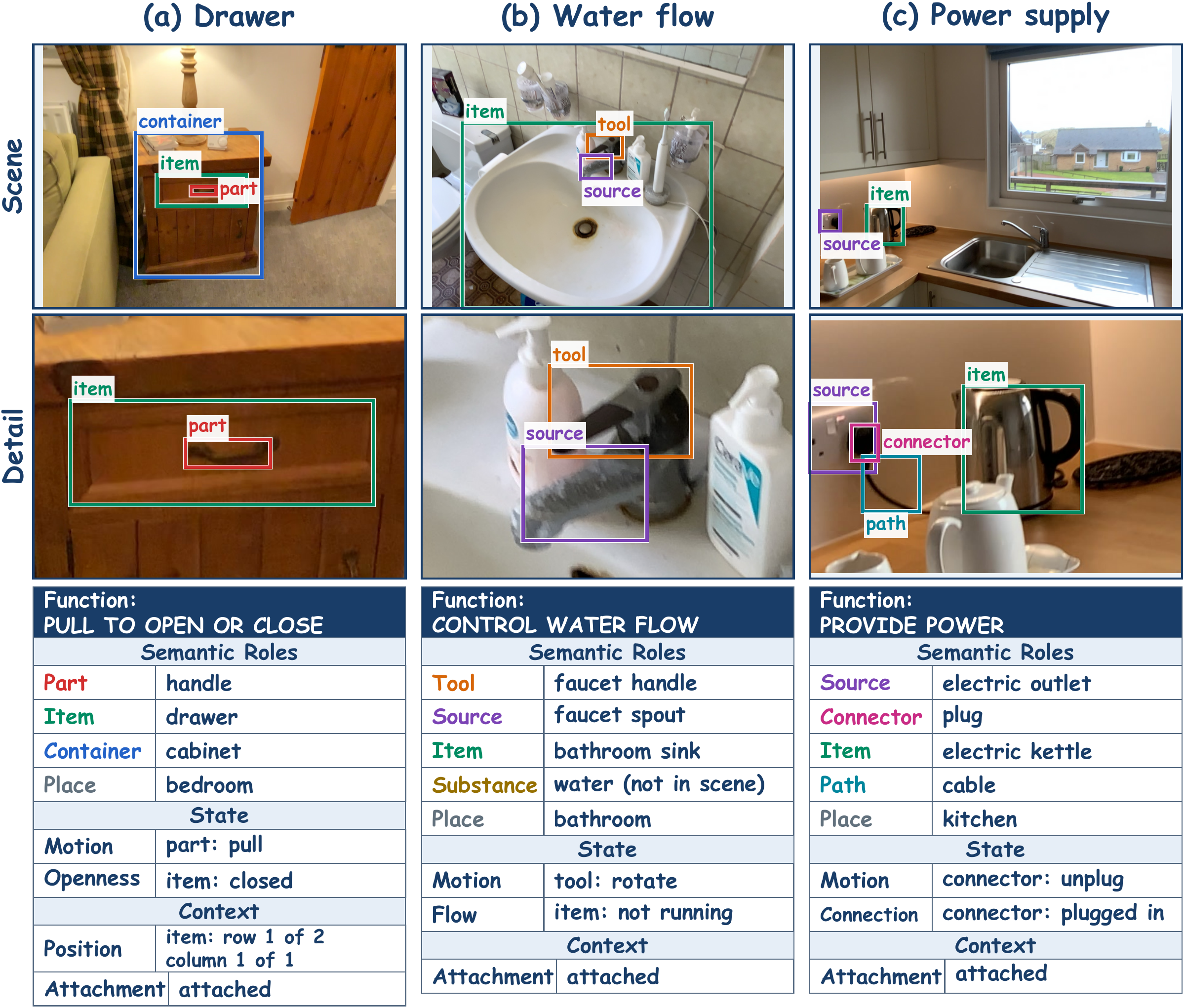}\vspace{-3pt}
\caption{\textbf{Semantic roles, manipulation attributes, current states and spatial context in \ours.} Colored labels and boxes identify semantic roles; tables record role values, motion and current states (State), and spatial context (Context).}
\label{fig:funframe-annotation-examples}
\vspace{-1em}
\end{figure}

As shown in Figure~\ref{fig:funframe-annotation-examples}, each role frame comprises two parts: a core multi-role frame representation and auxiliary components. The former organizes participating scene entities into function-specific semantic roles with visual grounding, while the latter provides two optional annotation components, State and Context, to support more demanding embodied interactions. Formally, the full frame is defined as:
\begin{equation}
\mathcal{F}_f=\bigl(
\underbrace{f,\,\mathcal{FR}_f}_{\text{Role structure}},
\textcolor{black!60}{
\underbrace{\mathcal{S}_f,\,\mathcal{C}_f}_{\text{Auxiliary}}
}
\bigr),
\label{eq:role-frame}
\end{equation}
where $f$ denotes the function category, $\mathcal{FR}_f$ the instantiated semantic roles, and $\mathcal{S}_f$ and $\mathcal{C}_f$\footnote{Both components are optional and provide supplementary information to support embodied interaction.} the auxiliary State and Context components, respectively. The core representation can be used independently of these auxiliary annotations.

\paragraph{Function-Centric Semantic Roles.}
For each function $f\in\mathcal{Y}$, we define a function-specific role template $T_f$ that specifies the semantic roles $\mathcal{R}_f\subseteq\mathcal{R}$ involved in the corresponding operation, following frame semantics~\cite{baker1998framenet} and visual situation recognition~\cite{yatskar2016situation,pratt2020swig}. Here, $\mathcal{Y}$ contains 31 function categories, while $\mathcal{R}$ comprises nine semantic roles shared across all templates, \ie, \texttt{item}, \texttt{part}, \texttt{tool}, \texttt{container}, \texttt{source}, \texttt{connector}, \texttt{path}, \texttt{substance}, and \texttt{place}. Instantiating $T_f$ with entities from a 3D scene yields the function-centric role assignments $\mathcal{FR}_f$, in which each participant is associated with its functional contribution and visual grounding:
\begin{equation}
\mathcal{FR}_f=\{(r,o_r,g_r)\mid r\in\mathcal{R}_f\},
\label{eq:semantic-roles}
\end{equation}
where $o_r$ is the scene entity filling semantic role $r$, and $g_r$ denotes its available geometric grounding. This includes reference-image boxes $\mathcal{B}_r=\{b_r^v\mid v\in V_r\}$ and, where available, 3D point masks stored as indices into the source scan. Here, $b_r^v$ denotes the box in reference view $v$, and $V_r$ contains at most two views in which $o_r$ is boxed. Per-view visibility labels mark $o_r$ as visible, hidden, or not in scene. In the \emph{provide power} example in Figure~\ref{fig:funframe-annotation-examples}c, the kettle (\texttt{item}) receives power from the outlet (\texttt{source}) through the plug (\texttt{connector}) and cable (\texttt{path}). The kitchen fills the scene-level \texttt{place} role and has no image box. Thus, $\mathcal{FR}_f=\{(\texttt{item},\allowbreak \text{kettle},\allowbreak \mbox{\rolebox{008C62}}),\allowbreak (\texttt{connector},\allowbreak \text{plug},\allowbreak \mbox{\rolebox{C92C85}}),\allowbreak (\texttt{source},\allowbreak \text{outlet},\allowbreak \mbox{\rolebox{7B43B5}}),\allowbreak (\texttt{path},\allowbreak \text{cable},\allowbreak \mbox{\rolebox{00869D}}),\allowbreak (\texttt{place},\allowbreak \text{kitchen},\allowbreak \emptyset)\}$, where colored squares denote image boxes.

\paragraph{Auxiliary Annotation Components.}
It comprises two components that enrich the semantic roles with how participants are operated and where they are located, which helps to tell apart similar controls, \eg, the handles of one cabinet. Entries in both components are attribute--value pairs; an entry that describes a specific participant is attached to its semantic role, \eg, \texttt{connector}: plugged in.

\emph{1) State} $\mathcal{S}_f$ records manipulation attributes, \ie, affordance, motion, pivot and grasp region, together with the current states of participants, \eg, whether a drawer is open, water is running or a plug is plugged in.

\emph{2) Context} $\mathcal{C}_f$ records spatial context, including whether the control is mounted on the item it operates or separate from it, the row and column position on a shared mounting surface, other controls that operate the same item or container, termed \emph{sibling controls}, and alternative sources that can serve the item. For example, when two handles open different drawers of one cabinet, the \texttt{item} role links each handle to its drawer, while $\mathcal{C}_f$ records the drawers' top-to-bottom order (Figure~\ref{fig:funframe-annotation-examples}a).

\subsection{Dataset Construction}
\label{sec:construction}

\begin{figure*}[t]
\centering
\includegraphics[width=0.92\textwidth]{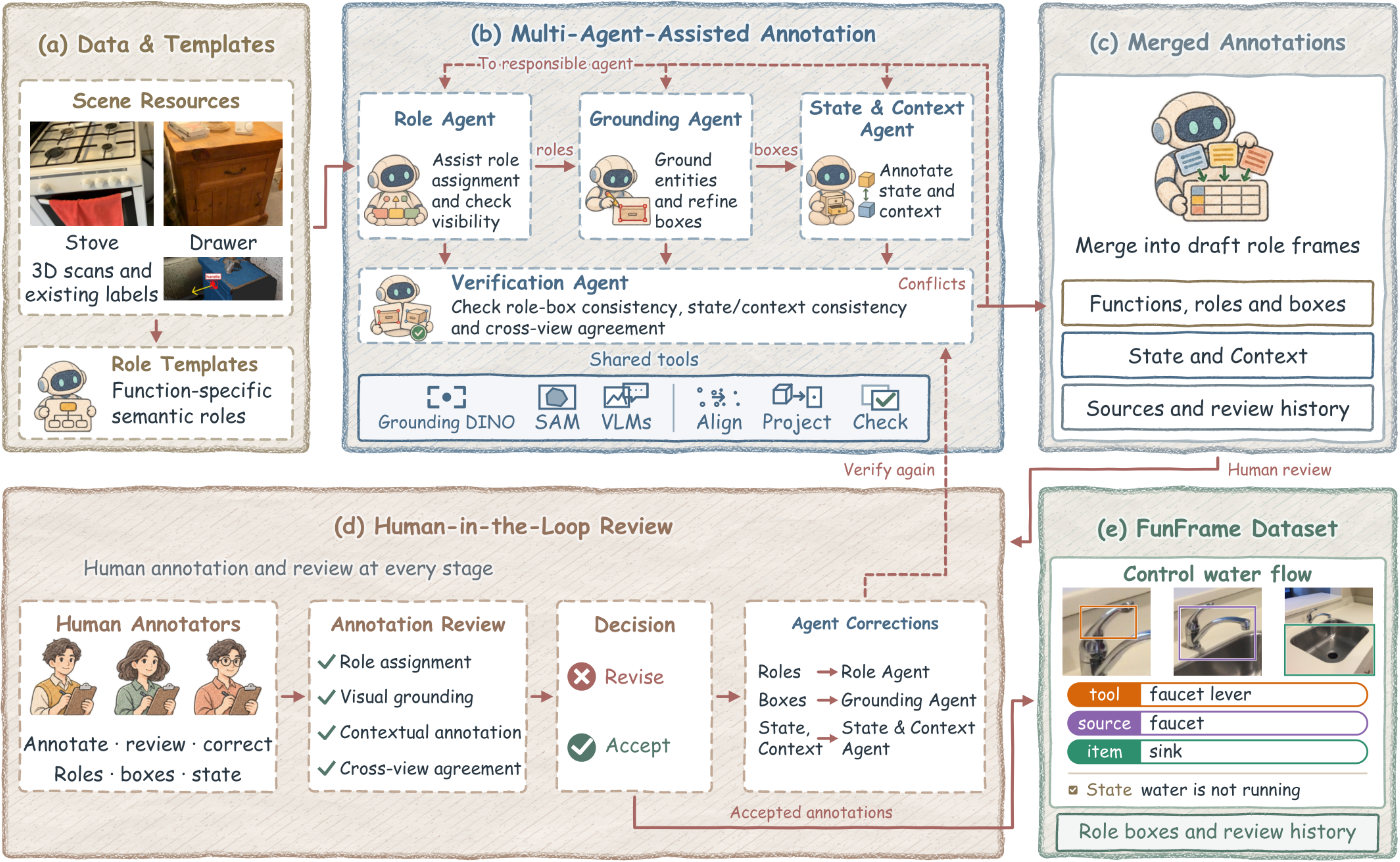}
\vspace{0.2em}
\caption{\textbf{Construction of \ours through multi-agent-assisted annotation with human-in-the-loop review.} (a) Construction starts from existing scene resources and function-specific role templates. (b) Human annotators perform role assignment, visual grounding and contextual annotation, assisted by three specialist agents; a Verification Agent checks the results. (c) The annotations are merged into draft role frames. (d) Human annotators review each frame and accept it or send corrections to the responsible agent for re-verification. (e)~Accepted frames contain grounded semantic roles, manipulation attributes, current states and spatial context.}
\label{fig:construction}
\vspace{-0.8em}
\end{figure*}

\noindent\textbf{Data Collection.}
To cover diverse functional interactions, we build \ours upon existing functional scene resources (Figure~\ref{fig:construction}a). Specifically, we re-annotate the 425 released OpenFunGraph relations~\cite{zhang2025openfungraph} in 34 scenes as a core collection, retaining their pairwise counterparts for comparison. We further incorporate functional annotations from SceneFun3D~\cite{delitzas2024scenefun3d} and other indoor 3D scenes~\cite{wald2019rio,dai2017scannet,straub2019replica,baruch2021arkitscenes} to broaden the coverage of functional interactions.

\noindent\textbf{Multi-Agent Annotation.} Existing object-level affordance annotations and pairwise functional relations often leave the roles and visual grounding of other interaction participants unspecified. Thus, we adopt \textit{\textbf{multi-agent-assisted annotation with human-in-the-loop review}}, in which human annotators perform role assignment, visual grounding and contextual annotation, while multiple LLM-based agents (\eg, GPT-6.1 Sol and Claude Opus 5.5) iteratively inspect the annotations and propose corrections for human review. Specifically, three specialist agents assist annotators, and a Verification Agent checks the results (Figure~\ref{fig:construction}b):

\emph{1) Role Agent.} Annotators assign participants to the roles in the function template, using proposals from Grounding DINO~\cite{liu2024groundingdino} and SAM~\cite{kirillov2023sam} to identify missing participants. The Role Agent checks the assignments and participant visibility, then passes the roles to the Grounding Agent.

\emph{2) Grounding Agent.} Annotators box visible participants in the reference images. Given the assigned roles, the Grounding Agent uses Qwen3-VL~\cite{qwen3vl} and geometric checks to flag boxes that enclose the wrong participant, such as a neighboring drawer front, and proposes refinements.

\emph{3) State \& Context Agent.} Using the assigned roles and boxes, this agent helps annotators record each participant's current state and spatial context. Motion comes from source annotations, and relative positions from scene geometry.

The Verification Agent checks the three agents' outputs for role-box consistency, State/Context consistency and cross-view agreement, routing conflicts back to the responsible agent. Human annotators review the merged frame (Figure~\ref{fig:construction}c--d) and either accept it into the dataset (Figure~\ref{fig:construction}e) or request corrections. Corrections go to the responsible agent and are verified again before human re-review.

\begin{figure*}[t]
\centering
\begin{subfigure}[b]{0.27\textwidth}
\centering
\includegraphics[width=\linewidth]{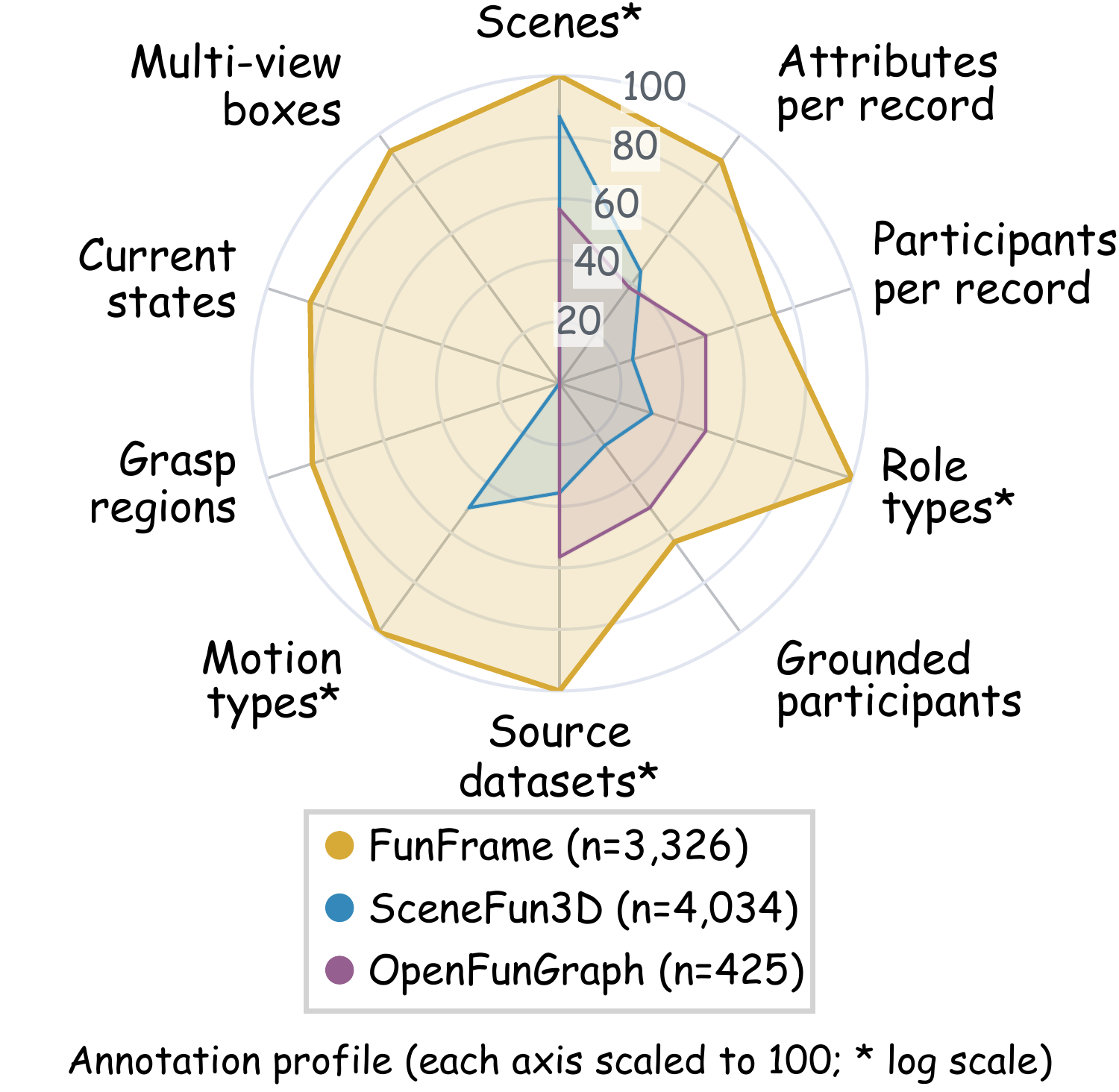}\vspace{-3pt}
\caption{Annotation profiles}
\label{fig:annotation-coverage}
\end{subfigure}\hfill
\begin{subfigure}[b]{0.27\textwidth}
\centering
\includegraphics[width=\linewidth]{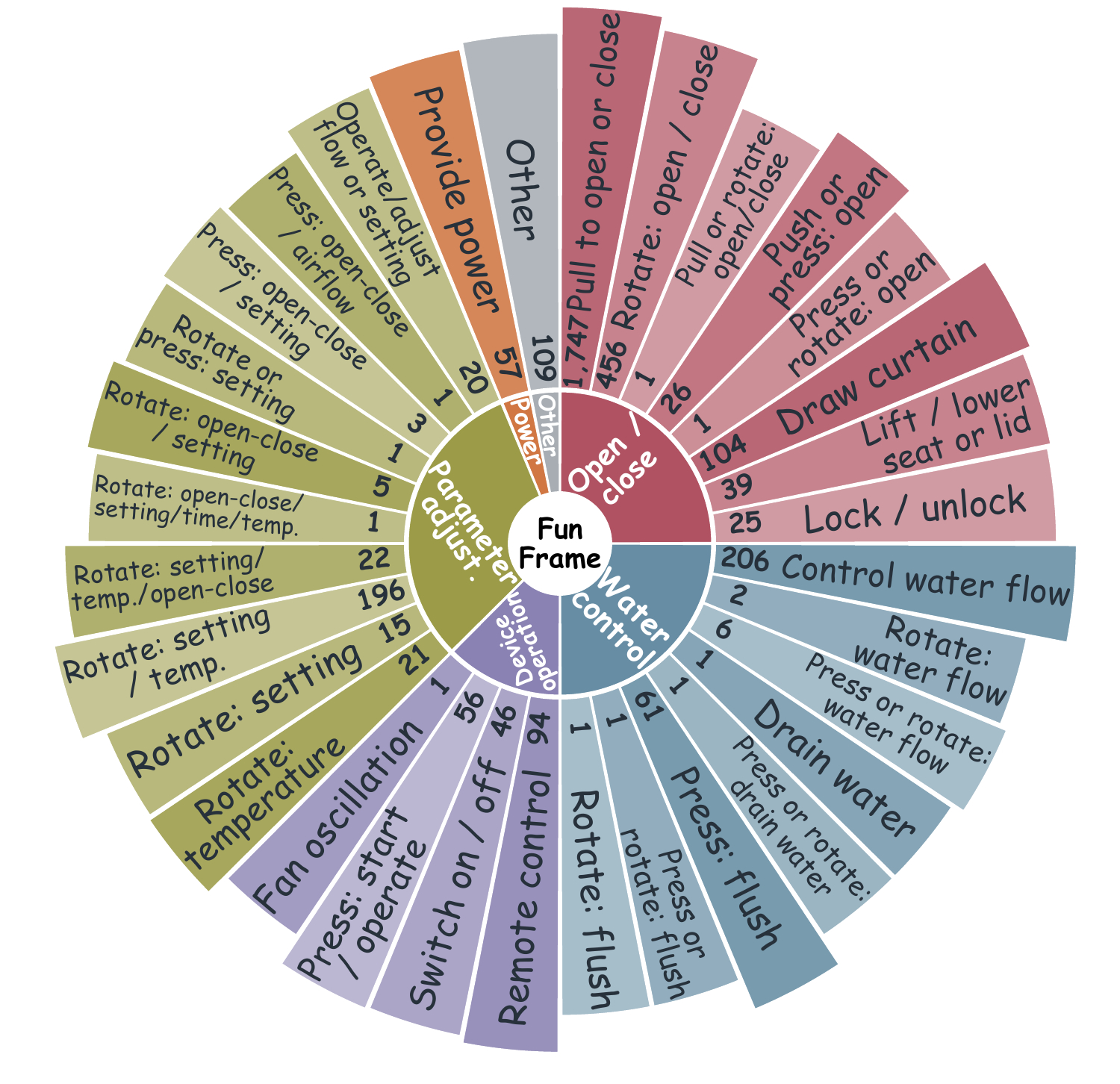}\vspace{-3pt}
\caption{Function distribution}
\label{fig:function-distribution}
\end{subfigure}\hfill
\begin{subfigure}[b]{0.36\textwidth}
\centering
\includegraphics[width=\linewidth]{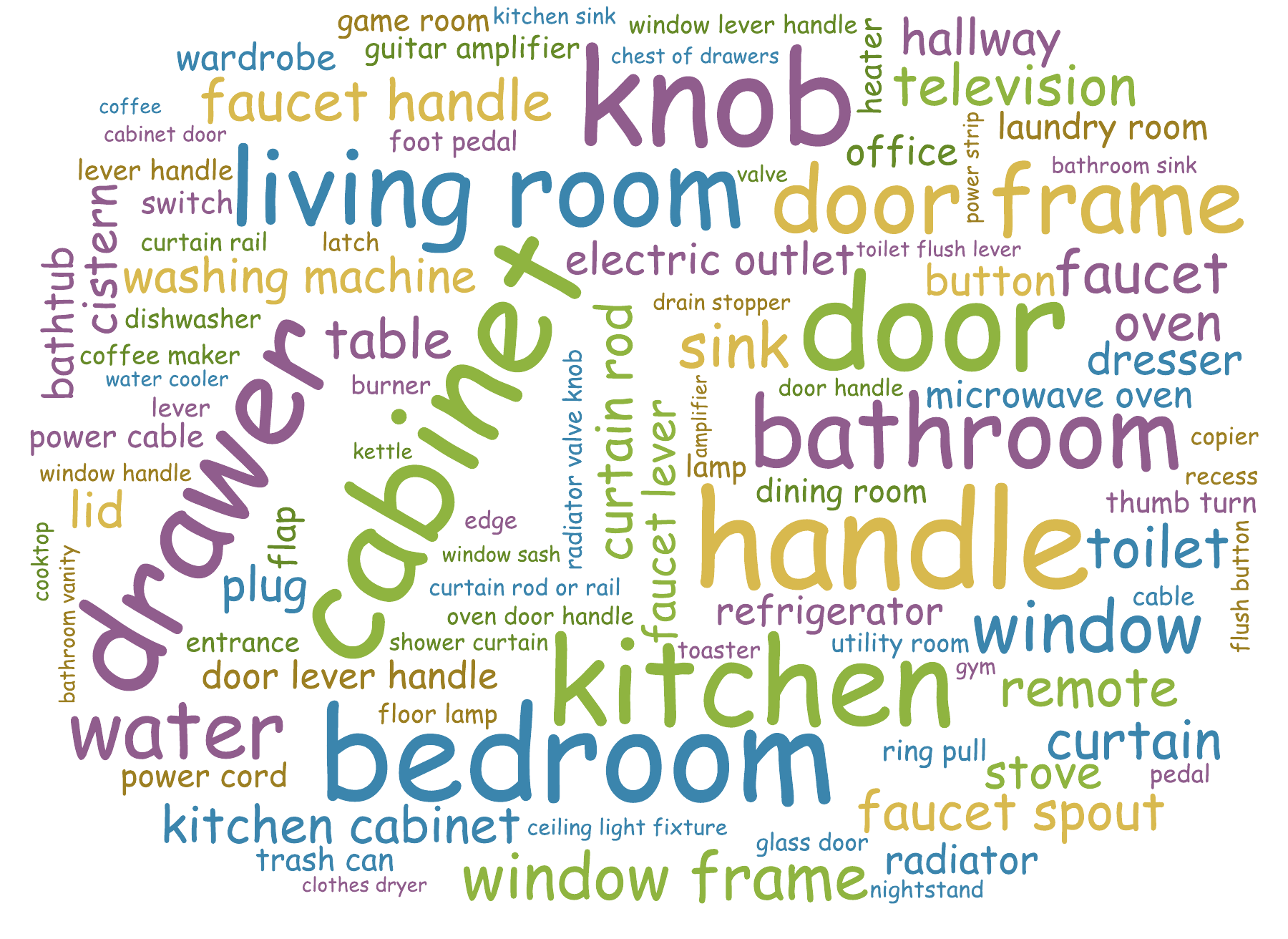}\vspace{-3pt}
\caption{Role values}
\label{fig:role-values}
\end{subfigure}
\caption{\textbf{Statistics of \ours.} (a) \textbf{Annotation profiles.} \ours versus SceneFun3D and OpenFunGraph. Axes span 0--100: starred axes show log-scaled counts normalized to each axis's maximum; the others show per-record means or percentages (definitions in Appendix~\ref{sec:dataset-details}). (b) \textbf{Function distribution.} Frame counts for 31 functions and Other (109 frames without an assigned function). Equal-angle sectors have log-scaled radii. (c) \textbf{Role values.} The 100 most frequent normalized role values across nine semantic roles, sized by frequency.}
\label{fig:statistics}\vspace{-1.0em}\end{figure*}

\subsection{Dataset Statistics}
\label{sec:statistics}

\ours contains 3,326 role frames across 535 indoor scenes, covering 31 function templates and nine semantic roles. Figure~\ref{fig:annotation-coverage} compares the annotation profiles of \ours, SceneFun3D~\cite{delitzas2024scenefun3d} and OpenFunGraph~\cite{zhang2025openfungraph}. \ours covers every compared annotation dimension, whereas the other two lack several, \eg, current states and multi-view boxes. In particular, 2,764 frames (83.1\%) contain at least three non-place roles with known semantic values and not marked absent, and 68.5\% of the core frames contain at least three semantic roles with resolved visibility, showing that most embodied interactions involve multiple entities with distinct functional roles. In the core, 1,102 role instances are grounded by bounding boxes (2.59 per frame).

Figure~\ref{fig:function-distribution} shows a long-tailed distribution of functions, where \emph{pull to open or close} accounts for 1,747 frames, while several functions appear only once. The role-value distribution (\cf~Figure~\ref{fig:role-values}) further reveals diverse functional components, \eg, handles, knobs, faucets, and plugs, as well as rooms filling the \texttt{place} role. Besides, 253 core frames involve sibling controls and 25 involve alternative sources, where function alone is insufficient to identify the intended target. Such cases further motivate the use of auxiliary State and Context annotations for embodied interaction.

\subsection{Benchmark Tasks}
\label{sec:task}

Based on \ours, we establish four benchmark tasks to evaluate functional scene understanding for embodied interaction. Formally, we use $q$ to denote an instruction, $I$ a scene image, $G$ a 3D scene graph with node geometry and spatial relations, and $\mathcal{M}_\theta(\cdot)$ the model with parameters $\theta$. A specified interactive element $e$ is given either as a bounding box $b_e$ in $I$ or as a node $n_e$ in $G$. Following \S\ref{sec:frames}, $\mathcal{Y}$ denotes the function categories, and we use $\mathcal{Z}$ to denote the nine affordance labels. The detailed formulations are as follows:

\begin{table*}[t]
\centering\small
\setlength{\tabcolsep}{2.5pt}
\newcommand{\clnum}[3]{\makebox[4.4em][l]{\makebox[1.9em][r]{#1}\ensuremath{^{\textcolor{gaingreen}{\scriptscriptstyle\boldsymbol{#3}}}_{\textcolor{gray}{#2}}}}}
\newcommand{\clna}{\makebox[4.4em]{---}}
\caption{\textbf{In-context function and affordance prediction} with frozen Qwen3-VL on pooled Test (\S\ref{sec:vtask-function}). FunFrame$^{*}$ uses function-centric semantic roles only, without State and Context. Four-shot baselines report mean $\pm$ sample SD over three runs; FunFrame$^{*}$ is one run. Scores are percentages. Bold marks FunFrame$^{*}$; arrows show differences from OpenFunGraph with the same model and shots (pp; zero omitted). $\dagger$ denotes OpenFunGraph-format relations derived from the frozen annotations shared by all layers; --- is not applicable.}
\label{tab:core-label-incontext}
\begin{tabular}{|l|r<{\hspace{3pt}}>{\centering\arraybackslash}p{2.8em}||cccc|cccc|}
\Xhline{1.0pt}
\hdr & & & \multicolumn{4}{c|}{2D (element box)} & \multicolumn{4}{c|}{3D (scene node)} \\
\hdr & & & \multicolumn{2}{c}{Function} & \multicolumn{2}{c|}{Affordance} & \multicolumn{2}{c}{Function} & \multicolumn{2}{c|}{Affordance} \\
\hdr \multirow{-3}{*}{Level} & \multirow{-3}{*}{Benchmark} & \multirow{-3}{*}{Shots} & Acc. & Macro-F1 & Micro-F1 & Exact-set & Acc. & Macro-F1 & Micro-F1 & Exact-set \\
\hhline{|=|==||====|====|}
\multicolumn{11}{|l|}{\textit{Qwen3-VL-8B-Instruct}} \\
\hline
\multirow{2}{*}{---} & \multirow{2}{*}{No layer} & 0 & \clnum{21.5}{}{} & \clnum{15.4}{}{} & \clnum{14.5}{}{} & \clnum{13.1}{}{} & \clnum{10.1}{}{} & \clnum{6.5}{}{} & \clnum{14.3}{}{} & \clnum{12.8}{}{} \\
 & & 4 & \clnum{55.4}{\pm1.6}{} & \clnum{17.4}{\pm1.2}{} & \clnum{42.1}{\pm0.8}{} & \clnum{37.6}{\pm0.7}{} & \clnum{46.6}{\pm1.6}{} & \clnum{8.5}{\pm1.3}{} & \clnum{33.5}{\pm0.9}{} & \clnum{30.8}{\pm0.5}{} \\
\hline
\multirow{4}{*}{Object} & \multirow{2}{*}{Element boxes} & 0 & \clnum{27.2}{}{} & \clnum{16.5}{}{} & \clnum{14.4}{}{} & \clnum{13.0}{}{} & \clna & \clna & \clna & \clna \\
 & & 4 & \clnum{52.2}{\pm0.8}{} & \clnum{16.9}{\pm1.0}{} & \clnum{37.5}{\pm1.3}{} & \clnum{33.5}{\pm1.4}{} & \clna & \clna & \clna & \clna \\
\cline{2-11}
 & \multirow{2}{*}{SceneFun3D} & 0 & \clnum{29.9}{}{} & \clnum{20.2}{}{} & \clnum{18.7}{}{} & \clnum{16.3}{}{} & \clnum{11.9}{}{} & \clnum{6.7}{}{} & \clnum{12.5}{}{} & \clnum{11.3}{}{} \\
 & & 4 & \clnum{58.2}{\pm0.4}{} & \clnum{24.4}{\pm1.3}{} & \clnum{52.3}{\pm0.7}{} & \clnum{47.1}{\pm1.0}{} & \clnum{46.4}{\pm0.4}{} & \clnum{11.5}{\pm1.5}{} & \clnum{35.0}{\pm1.0}{} & \clnum{31.8}{\pm1.2}{} \\
\hline
\multirow{2}{*}{Pairwise} & \multirow{2}{*}{OpenFunGraph$^{\dagger}$} & 0 & \clnum{35.3}{}{} & \clnum{21.3}{}{} & \clnum{16.6}{}{} & \clnum{14.9}{}{} & \clnum{13.4}{}{} & \clnum{8.1}{}{} & \clnum{13.2}{}{} & \clnum{11.8}{}{} \\
 & & 4 & \clnum{60.4}{\pm0.8}{} & \clnum{25.2}{\pm1.2}{} & \clnum{50.5}{\pm0.6}{} & \clnum{45.1}{\pm0.5}{} & \clnum{50.5}{\pm1.0}{} & \clnum{11.5}{\pm0.2}{} & \clnum{34.4}{\pm2.1}{} & \clnum{31.4}{\pm1.7}{} \\
\hline
\multirow{2}{*}{Frame} & \multirow{2}{*}{\textbf{FunFrame}$^{*}$} & 0 & \clnum{\textbf{41.7}}{}{\uparrow6.4} & \clnum{\textbf{21.8}}{}{\uparrow0.5} & \clnum{\textbf{20.5}}{}{\uparrow3.9} & \clnum{\textbf{16.9}}{}{\uparrow2.0} & \clnum{\textbf{16.1}}{}{\uparrow2.7} & \clnum{\textbf{7.3}}{}{\textcolor{black}{\downarrow0.8}} & \clnum{\textbf{13.8}}{}{\uparrow0.6} & \clnum{\textbf{12.3}}{}{\uparrow0.6} \\
 & & 4 & \clnum{\textbf{94.7}}{}{\uparrow34.4} & \clnum{\textbf{55.5}}{}{\uparrow30.3} & \clnum{\textbf{88.1}}{}{\uparrow37.5} & \clnum{\textbf{85.1}}{}{\uparrow40.0} & \clnum{\textbf{93.2}}{}{\uparrow42.7} & \clnum{\textbf{46.3}}{}{\uparrow34.8} & \clnum{\textbf{84.3}}{}{\uparrow49.9} & \clnum{\textbf{81.2}}{}{\uparrow49.8} \\
\hhline{|=|==||====|====|}
\multicolumn{11}{|l|}{\textit{Qwen3-VL-32B-Instruct}} \\
\hline
\multirow{2}{*}{---} & \multirow{2}{*}{No layer} & 0 & \clnum{35.1}{}{} & \clnum{22.3}{}{} & \clnum{16.0}{}{} & \clnum{13.0}{}{} & \clnum{21.0}{}{} & \clnum{12.5}{}{} & \clnum{16.9}{}{} & \clnum{13.9}{}{} \\
 & & 4 & \clnum{56.5}{\pm1.2}{} & \clnum{25.2}{\pm3.5}{} & \clnum{42.6}{\pm1.4}{} & \clnum{37.9}{\pm1.0}{} & \clnum{41.7}{\pm0.4}{} & \clnum{12.4}{\pm1.2}{} & \clnum{33.2}{\pm0.7}{} & \clnum{28.7}{\pm0.7}{} \\
\hline
\multirow{4}{*}{Object} & \multirow{2}{*}{Element boxes} & 0 & \clnum{40.0}{}{} & \clnum{23.9}{}{} & \clnum{17.5}{}{} & \clnum{14.7}{}{} & \clna & \clna & \clna & \clna \\
 & & 4 & \clnum{57.3}{\pm0.6}{} & \clnum{24.9}{\pm3.1}{} & \clnum{42.6}{\pm0.1}{} & \clnum{37.7}{\pm0.2}{} & \clna & \clna & \clna & \clna \\
\cline{2-11}
 & \multirow{2}{*}{SceneFun3D} & 0 & \clnum{42.7}{}{} & \clnum{31.2}{}{} & \clnum{23.1}{}{} & \clnum{19.0}{}{} & \clnum{17.2}{}{} & \clnum{14.6}{}{} & \clnum{20.1}{}{} & \clnum{15.6}{}{} \\
 & & 4 & \clnum{63.0}{\pm0.4}{} & \clnum{34.3}{\pm1.4}{} & \clnum{57.6}{\pm0.7}{} & \clnum{52.5}{\pm0.8}{} & \clnum{40.2}{\pm1.0}{} & \clnum{16.3}{\pm1.1}{} & \clnum{35.8}{\pm1.8}{} & \clnum{30.8}{\pm1.4}{} \\
\hline
\multirow{2}{*}{Pairwise} & \multirow{2}{*}{OpenFunGraph$^{\dagger}$} & 0 & \clnum{47.3}{}{} & \clnum{26.9}{}{} & \clnum{21.6}{}{} & \clnum{18.3}{}{} & \clnum{23.6}{}{} & \clnum{16.1}{}{} & \clnum{19.5}{}{} & \clnum{15.5}{}{} \\
 & & 4 & \clnum{66.4}{\pm0.5}{} & \clnum{34.6}{\pm1.2}{} & \clnum{58.6}{\pm0.7}{} & \clnum{53.4}{\pm0.9}{} & \clnum{44.0}{\pm1.2}{} & \clnum{22.4}{\pm2.9}{} & \clnum{36.5}{\pm0.6}{} & \clnum{31.2}{\pm0.6}{} \\
\hline
\multirow{2}{*}{Frame} & \multirow{2}{*}{\textbf{FunFrame}$^{*}$} & 0 & \clnum{\textbf{47.7}}{}{\uparrow0.4} & \clnum{\textbf{29.1}}{}{\uparrow2.2} & \clnum{\textbf{22.8}}{}{\uparrow1.2} & \clnum{\textbf{19.1}}{}{\uparrow0.8} & \clnum{\textbf{29.0}}{}{\uparrow5.4} & \clnum{\textbf{16.2}}{}{\uparrow0.1} & \clnum{\textbf{21.9}}{}{\uparrow2.4} & \clnum{\textbf{17.5}}{}{\uparrow2.0} \\
 & & 4 & \clnum{\textbf{95.4}}{}{\uparrow29.0} & \clnum{\textbf{60.1}}{}{\uparrow25.5} & \clnum{\textbf{90.6}}{}{\uparrow31.9} & \clnum{\textbf{87.6}}{}{\uparrow34.1} & \clnum{\textbf{83.0}}{}{\uparrow39.0} & \clnum{\textbf{43.0}}{}{\uparrow20.6} & \clnum{\textbf{77.5}}{}{\uparrow41.0} & \clnum{\textbf{74.0}}{}{\uparrow42.9} \\
\hline
\end{tabular}
\vspace{-1.3em}
\end{table*}

\begin{figure*}[t]
\centering
\includegraphics[width=0.92\textwidth]{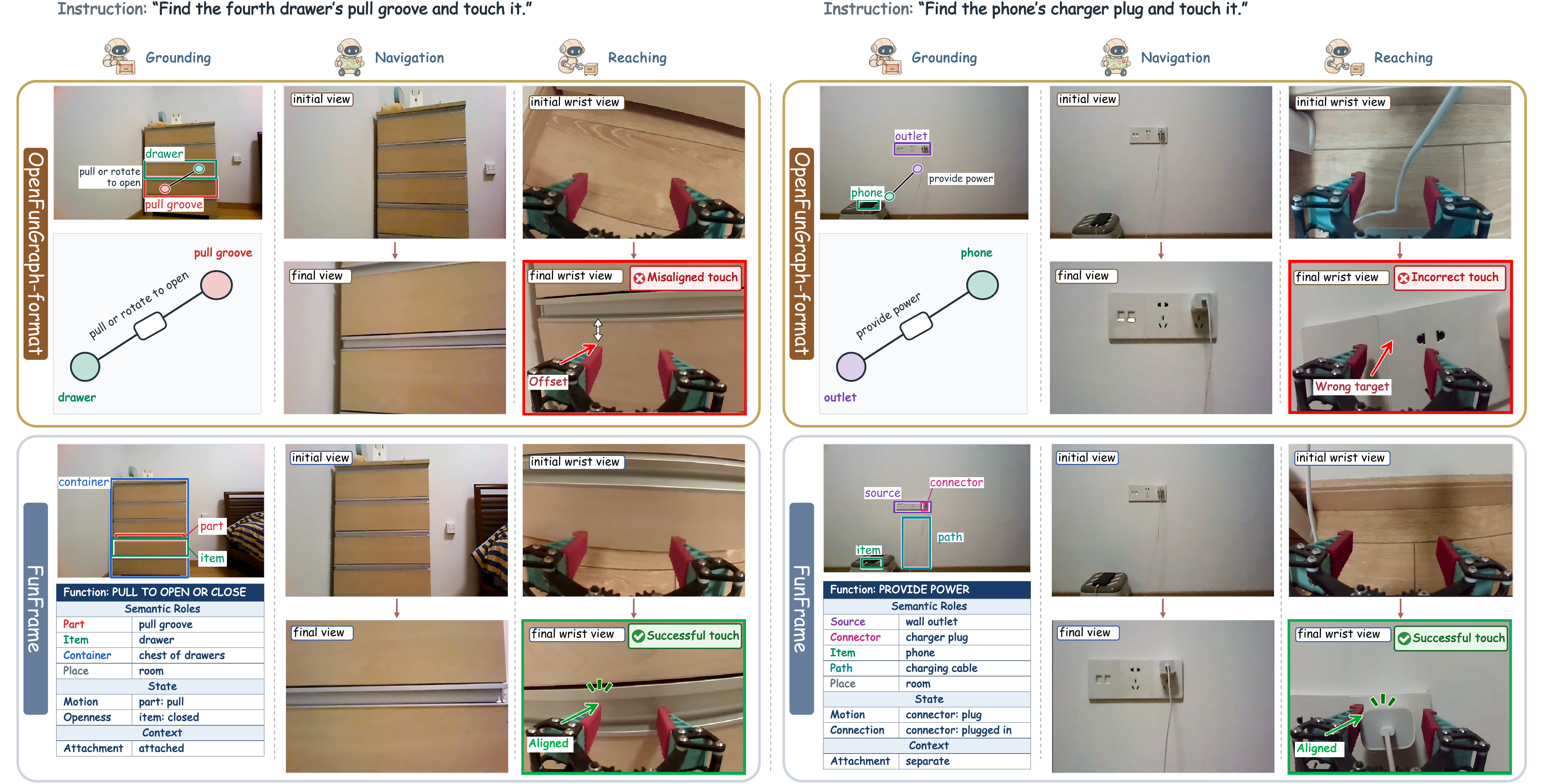}
\caption{\textbf{Real-robot functional component localization.} Each example shows grounding, navigation and reaching. Left: drawer example; right: charger example. OpenFunGraph-format relations (top) link pairs of entities; \ours (bottom) represents grounded semantic roles with State and Context. Green and red frames indicate successful and unsuccessful touches in the final wrist views.}
\label{fig:real-robot}
\end{figure*}

\noindent\textbf{Task 1: 2D Instruction Grounding.} This task evaluates the model's ability to locate the functional component required by an instruction in an image. The objective is to predict the bounding box $\hat{b}$ of the element to operate:
\begin{equation}
\hat{b}=\mathcal{M}_\theta(I,q).
\end{equation}

\noindent\textbf{Task 2: 3D Instruction Grounding.} This task evaluates the same ability in a 3D scene. The objective is to select the node $\hat{n}$ of the element to operate from the scene graph:
\begin{equation}
\hat{n}=\mathcal{M}_\theta(G,q).
\end{equation}

\noindent\textbf{Task 3: Function Prediction.} This task evaluates whether the model understands what an interactive element accomplishes. The objective is to predict the function category $\hat{f}\in\mathcal{Y}$ of the specified element $e$:
\begin{equation}
\hat{f}=\mathcal{M}_\theta(I,b_e)\quad\text{or}\quad\hat{f}=\mathcal{M}_\theta(G,n_e).
\end{equation}

\noindent\textbf{Task 4: Affordance Prediction.} This task evaluates whether the model understands how an interactive element is operated. The objective is to predict the affordance set $\hat{\mathcal{A}}\subseteq\mathcal{Z}$ of the specified element $e$, \eg, $\{\texttt{hook\_pull}\}$ or $\{\texttt{plug\_in},\texttt{unplug}\}$:
\begin{equation}
\hat{\mathcal{A}}=\mathcal{M}_\theta(I,b_e)\quad\text{or}\quad\hat{\mathcal{A}}=\mathcal{M}_\theta(G,n_e).
\end{equation}
The grounding tasks contain 1,840 instructions derived from SceneFun3D task descriptions, split by scene into training, validation and two test sets (Appendix~\ref{sec:dataset-details}). Beyond overall accuracy, 3D instruction grounding reports two harder subsets, Multi.\ and Sibling, in which other candidates share the answer's function and affected object. Function and affordance prediction are scored against native labels from official or ground-truth source annotations.

\section{Benchmark Protocol}
\label{sec:method}

We evaluate each annotation structure on the four benchmark tasks in two settings, both with Qwen3-VL~\cite{qwen3vl}\footnote{Implementation details are provided in Appendix~\ref{sec:protocol-details}.}. In-context evaluation tests whether the structure helps a frozen model as input; supervised fine-tuning (SFT) and reinforcement learning test whether learning to generate it helps.

\paragraph{Annotation layers.}
We serialize each annotation structure as an \emph{annotation layer}, \ie, a structured text description of the scene that the model receives as input or generates as an intermediate output. The layers differ in the unit they describe. \emph{No layer} uses the image or scene graph alone. Object-level layers describe single elements, as candidate boxes (\emph{Element boxes}, 2D only) or with their affordances and motions (\emph{SceneFun3D-style}). The pairwise layer represents interactions through \emph{OpenFunGraph-format relations} between scene entities; task-specific construction and annotation sources are given in Appendix~\ref{sec:protocol-details}. \ours describes whole interactions: its \emph{roles-only} layer, denoted FunFrame$^{*}$ in tables, contains function-specific semantic roles and their grounded participants, and the full \ours layer adds \emph{State} and \emph{Context}, describing participant conditions and spatial relationships (\S\ref{sec:frames}).

\paragraph{In-context evaluation.}
Frozen Qwen3-VL-8B-Instruct and Qwen3-VL-32B-Instruct receive the annotation layer and zero or four demonstrations~\cite{brown2020gpt3,alayrac2022flamingo} from training scenes other than the query scene. Query annotations never mark the grounding target. For function and affordance prediction, we mask function, affordance, motion and rule-derived motion parameters, leaving semantic roles, current states and spatial context in the \ours layer.

\paragraph{Supervised fine-tuning and reinforcement learning.}
We fine-tune Qwen3-VL-8B-Instruct with LoRA~\cite{hu2022lora} to generate an intermediate description in the annotation-layer format before the answer. This description covers the scene annotation in 2D and the relevant candidates' annotations in 3D. We further optimize the fine-tuned model with Group Relative Policy Optimization (GRPO)~\cite{shao2024deepseekmath,liu2025drgrpo,guo2025deepseekr1}, using the task score and an output-format term as the reward.

\section{Experiments}
\label{sec:experiments}

\paragraph{Experimental setup.}
We score 2D grounding by Acc@0.5~\cite{mao2016refcocog,yu2016refcoco,deng2021transvg}, Acc@0.25 and mean IoU (mIoU) against the answer boxes of each test photo (Appendix~\ref{sec:dataset-details}). We score 3D grounding by node accuracy over all queries (Overall) and on two harder subsets: Multi.\ (candidates share the answer's function and affected object) and Sibling (non-answer controls differ from the answer in position or state). Function prediction is scored by accuracy and macro-F1, and affordance prediction by micro-F1 and exact-set accuracy. All annotation layers are evaluated on the same frozen test queries and answer sets with identical metrics (Appendix~\ref{sec:protocol-details}). Grounding results are means and sample standard deviations over three four-shot runs or three training seeds, and zero-shot results are single greedy runs; function and affordance SFT and GRPO results are means and sample standard deviations over three seeds. Appendix~\ref{sec:results-details} contains the remaining result tables.

\subsection{In-Context Instruction Grounding}
\label{sec:sg3d-icl}
\paragraph{Grounding with supplied annotations.}
Role frames lead in both modalities (Appendix~\ref{sec:results-details}). With frozen Qwen3-VL-32B-Instruct and four demonstrations, \ours reaches 83.1\% Acc@0.5 in 2D and 60.7\% node accuracy in 3D, versus 57.8\% and 35.1\% for the strongest four-shot baselines.

\paragraph{Semantic roles, State and Context.}
With four demonstrations and Qwen3-VL-32B-Instruct, the roles-only layer improves Sibling accuracy from 20.3\% with OpenFunGraph-format relations to 23.5\%, showing that grounded semantic roles already help. Adding State and Context raises it to 55.3\%. State and Context therefore distinguish controls sharing a function and affected object.

\paragraph{Model scale and demonstrations.}
Scaling Qwen3-VL from 8B to 32B improves \ours grounding in both modalities, and four demonstrations further improve 3D grounding at both scales.

\subsection{Learning from Functional Annotations}
\label{sec:sg3d-train}
\paragraph{3D instruction grounding.}
With role frames as supervision, Qwen3-VL-8B-Instruct reaches 57.5\% node accuracy after SFT, versus an OpenFunGraph-format mean of 32.1\% (Appendix~\ref{sec:results-details}). The margin widens on Multi.\ and Sibling.

\paragraph{2D instruction grounding.}
In 2D, full \ours performs on par with OpenFunGraph-format relations after SFT and GRPO, within 0.5 pp on all three box-grounding metrics.

\subsection{Function and Affordance Prediction}
\label{sec:vtask-function}
\paragraph{Label distribution.}
Function labels in the test set are imbalanced, so accuracy largely rewards predicting frequent functions: \emph{pull to open or close} accounts for most 2D and 3D queries. We therefore also compare layers by macro-F1, which weights function categories equally.

\paragraph{In-context evaluation.}
We supply only the function-centric semantic roles (FunFrame$^{*}$) to align the information more closely with the baseline representations. With Qwen3-VL-8B-Instruct and four demonstrations, the roles-only layer outperforms OpenFunGraph-format relations in function accuracy and macro-F1 in 2D and 3D, raising 3D macro-F1 from 11.5\% to 46.3\% (Table~\ref{tab:core-label-incontext}). Separately, State and Context raise 3D macro-F1 to 49.6\% and 50.9\%, and State raises affordance micro-F1 to 86.0\% (Table~\ref{tab:role-state-context-ablation}).

\begin{table}[t]
\centering\footnotesize
\setlength{\tabcolsep}{2.4pt}
\caption{\textbf{State and Context ablation} for four-shot 3D in-context function and affordance prediction with frozen Qwen3-VL-8B-Instruct on pooled Test. Scores are percentages. $^{*}$ and $\dagger$ follow Table~\ref{tab:core-label-incontext}.}
\label{tab:role-state-context-ablation}
\begin{tabular}{|l|ccc|cc|cc|}
\Xhline{1.0pt}
\hdr & & & & \multicolumn{2}{c|}{Function} & \multicolumn{2}{c|}{Affordance} \\
\hdr Setting & Roles & State & Context & Acc. & \makecell{Macro-\\F1} & \makecell{Micro-\\F1} & \makecell{Exact-\\set} \\
\hhline{|=|===|==|==|}
\multicolumn{4}{|l|}{OpenFunGraph$^{\dagger}$} & 50.5 & 11.5 & 34.4 & 31.4 \\
\hline
\textbf{FunFrame}$^{*}$ & \cmark & --- & --- & \textbf{93.2} & \textbf{46.3} & \textbf{84.3} & \textbf{81.2} \\
\quad + State & \cmark & \cmark & --- & \textbf{94.5} & \textbf{49.6} & \textbf{86.0} & \textbf{83.1} \\
\quad + Context & \cmark & --- & \cmark & \textbf{95.2} & \textbf{50.9} & \textbf{83.2} & \textbf{79.9} \\
\textbf{FunFrame} & \cmark & \cmark & \cmark & \textbf{94.3} & \textbf{49.1} & \textbf{82.8} & \textbf{79.5} \\
\hline
\end{tabular}
\end{table}

\paragraph{Supervised fine-tuning and reinforcement learning.}
After SFT, \ours reaches 41.7\% 3D macro-F1, versus 33.3\% for OpenFunGraph-format relations (Appendix~\ref{sec:results-details}).

\subsection{Analysis of Spatial Context}
\label{sec:diagnostics}
Removing Context's position fields (\S\ref{sec:frames}) lowers the in-context 3D node accuracy of frozen Qwen3-VL-32B-Instruct from 53.6\% to 41.6\% without demonstrations, and also with four demonstrations (Appendix~\ref{sec:results-details}).

\subsection{Real-Robot Component Localization}
\label{sec:real-robot}
Figure~\ref{fig:real-robot} shows two real-robot examples of instruction-guided component localization, comparing \ours role frames with OpenFunGraph-format relations. The quantitative comparison is provided in the supplementary material.

\paragraph{Qualitative analysis.}
In the charger example, as with the kettle in \S\ref{sec:intro}, the instruction names a device, but the robot must touch its plug. The displayed pairwise \emph{provide power} relation links the outlet and phone without representing the plug; the arm touches the outlet. The role frame grounds the plug as \texttt{connector} and links it to the phone (\texttt{item}); the arm touches the plug. In the drawer example, the pairwise annotation marks the pull groove with a box covering much of the drawer front, and the touch is offset from the groove. The role frame grounds the groove as the \texttt{part} of its drawer within the chest of drawers, and the arm touches it. Explicit role grounding links the named device to the component the robot must touch.

\section{Conclusion}
\label{sec:conclusion}
We present \ours, a function-centric benchmark for embodied interaction in 3D scenes, where each function defines the semantic roles of an interaction. Grounded semantic roles identify which entities participate in a function and what part each plays, while State and Context supplement these roles with participant conditions and spatial relationships. We establish four benchmark tasks, \ie, 2D and 3D instruction grounding, function prediction and affordance prediction, to compare object-level, pairwise and role-frame annotations. With full \ours annotations, models score higher than the object-level and pairwise baselines on 3D grounding after training and on both grounding tasks in frozen-model inference. In the frozen-model comparison, adding State and Context to grounded roles yields a larger gain in 3D than in 2D.

\section*{LLM Usage Statement}
\noindent\textbf{LLM-assisted research and writing.} Claude (Anthropic) and ChatGPT (OpenAI) were used to assist with language polishing and grammatical refinement of the manuscript, as well as the generation and refinement of portions of the experimental code. All AI-assisted code was reviewed and tested by the authors. The authors take full responsibility for the technical content and experimental results.

{
\small
\bibliographystyle{ieeenat_fullname}
\bibliography{main}
}
\clearpage
\appendix
\renewcommand{\dblfloatpagefraction}{0.8}
\section*{Appendix}
This appendix is organized as follows:
\begin{itemize}
\item Appendix~\ref{sec:dataset-details}: dataset sources, annotations, splits, and task subsets.
\item Appendix~\ref{sec:protocol-details}: implementation and evaluation protocol.
\item Appendix~\ref{sec:results-details}: additional quantitative results.
\end{itemize}

\section{Dataset Details}
\label{sec:dataset-details}

\noindent\textbf{Source coverage.} The core re-annotates the 425 released OpenFunGraph relations in 34 scenes and contains 195 SceneFun3D and 230 FunGraph3D records. The supplement adds 2,245 SceneFun3D records from 219 scenes. The extension contains 656 records from 316 scenes: 349 3RScan, 235 ScanNet, 51 SceneFun3D, 16 Replica and five ARKitScenes records. The extension's 34 SceneFun3D scenes also occur in the supplement, so the union has 535 distinct scenes. Collection-level split labels are retained as provenance: the core has 425 test records; the supplement has 1,810 train and 435 validation records; the extension has 515 train, 109 development and 32 unassigned records. Table~\ref{tab:dataset} compares the annotation units of related resources.

\begin{table*}[t]
\centering\small
\setlength{\tabcolsep}{3pt}
\caption{\textbf{Annotation units, grounding formats and recorded information of related resources.}}
\label{tab:dataset}
\begin{tabular}{|l|>{\raggedright\arraybackslash}p{0.16\textwidth}||>{\raggedright\arraybackslash}p{0.17\textwidth}|>{\raggedright\arraybackslash}p{0.20\textwidth}|>{\raggedright\arraybackslash}p{0.28\textwidth}|}
\Xhline{1.0pt}
\hdr Level & Resource & Annotation unit & Grounding & Organized information \\
\hhline{|=|=||=|=|=|}
Object & SceneFun3D~\cite{delitzas2024scenefun3d} & Functional element & 3D element masks & Affordances, motions and task descriptions \\
\hline
Pairwise & OpenFunGraph~\cite{zhang2025openfungraph} & Element--object pair & 3D scene nodes & Directed functional relations \\
\hline
\multirow{2}{*}{Frame} & SWiG~\cite{pratt2020swig} & Verb-role frame & Image boxes & Situation participants and their roles \\
\cline{2-5}
 & \textbf{\ours} & Functional role frame & Image role boxes in 3D scenes & Semantic roles, manipulation attributes, current states and spatial context \\
\hline
\end{tabular}
\end{table*}

\noindent\textbf{Native-label availability.}
The release contains 3,217 known function labels, 2,711 official or ground-truth affordance sets, and 2,602 records with both. Native affordance targets are complete nonempty sets drawn from nine action labels with official or ground-truth provenance. Descriptive affordance strings remain annotation fields rather than native target classes.

\noindent\textbf{Function categories and role templates.} The 109 frames without a function label retain official element and affordance annotations. The released schema defines semantic roles for 31 available functions, with nine roles in total, including a place role for the room in each template. Role frames describe functions available in the scene, whether or not an operation is occurring in the reference image. Role instances carry separate semantic values and visibility labels. Inapplicable roles are marked absent; unresolved semantic values and unresolved visibility are recorded separately.

\noindent\textbf{Semantic roles, manipulation attributes, current states and spatial context.}
The nine semantic roles are defined as follows. The \texttt{item} is what the function opens, adjusts, powers or otherwise acts on. The \texttt{part} is the piece that a person grips and that moves with the item, such as a drawer handle. The \texttt{tool} is what a person operates to affect the item, such as a stove knob. The \texttt{container} is the larger object to which the item belongs. The \texttt{source}, such as a faucet spout or outlet, supplies water or power. The \texttt{connector} links an item to its power source, and the \texttt{path} is a physical route, such as a power cable or curtain rail. The \texttt{substance} is the material that flows, and \texttt{place} names the room. Each template also provides a sentence pattern that verbalizes its filled roles as one interaction. Visible participants are boxed in up to two reference images per frame. Manipulation attributes comprise affordance, motion, pivot and grasp region. Current states record the conditions of participants, \eg, whether a drawer is open. Spatial context records whether the control is mounted on the item it operates or separate from it, sibling controls, other sources that can serve the item, and the row and column position on a shared mounting surface.

\begin{figure*}[t]
\centering
\includegraphics[width=\textwidth]{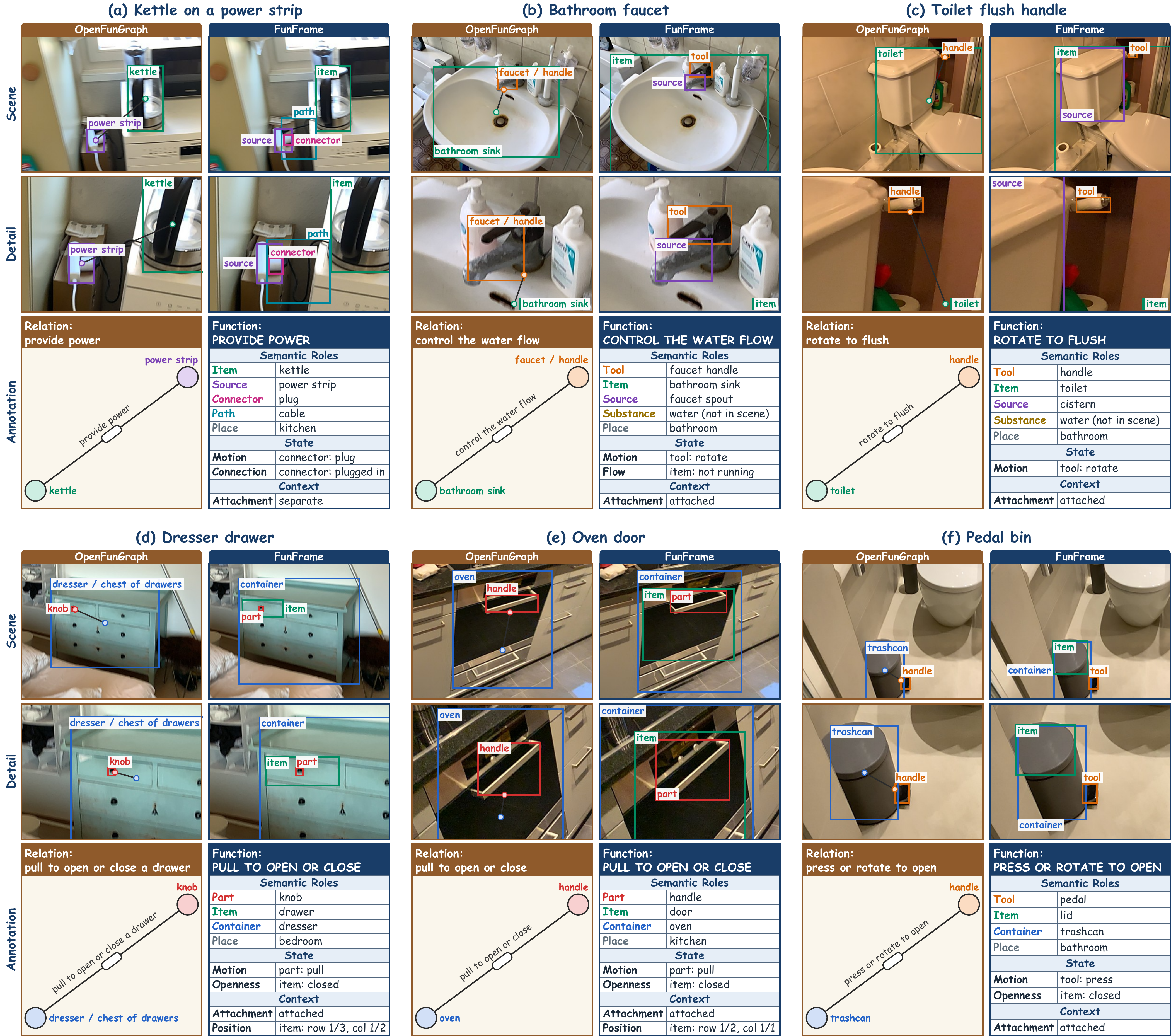}
\vspace{-1.2em}
\caption{\textbf{OpenFunGraph relations and \ours role frames.} Each group shows two RGB views of one frame. Left: the OpenFunGraph relation links the interactive element to the affected object. Right: \ours grounds each participant in its semantic role.}
\label{fig:annotation-compare}
\end{figure*}

\noindent\textbf{Annotation examples.} Figure~\ref{fig:annotation-compare} compares the two annotation units on six frames. An OpenFunGraph-format relation links one interactive element to one affected object, whereas a \ours frame grounds each participant in a function-specific role, such as the plug as \texttt{connector} and the faucet spout as \texttt{source}.

\noindent\textbf{Construction details.}
Motion information comes from the source annotations where available. Geometric rules locate pivots and grasp regions and order controls on their shared mounting surface. Annotators record current states, such as whether a drawer is open, from the images with the State \& Context Agent.

\noindent\textbf{Annotation-profile axes.}
In Figure~\ref{fig:annotation-coverage}, a record is a \ours frame, a SceneFun3D element or an OpenFunGraph relation. Axes measure annotation availability and span 0--100: starred axes show log-scaled counts normalized to the largest value on each axis, and the others show per-record means or percentages. Attribute means are scaled by $100/13$, and the two participant axes by $100/4$. Grounded participants are counted from image boxes for \ours and from 3D masks for the other resources.

\noindent\textbf{Participant-count definitions.}
Dataset statistics describe the released dataset. The semantic participant count includes non-place roles with nonempty semantic values other than \texttt{unknown}, \texttt{undetermined}, \texttt{?} or \texttt{absent}, whose visibility is not marked absent. A known semantic value counts even when visibility is unknown. At least three such participants occur in 2,764 of 3,326 frames (83.1\%): 330 core, 2,021 supplement and 413 extension frames. The visibility-resolved count instead counts non-place roles labeled visible, hidden or \texttt{not\_in\_scene}, using the visibility label rather than a separate semantic-value test. At least three such roles occur in 2,163 frames (65.0\%): 291 of the 425 core frames (68.5\%), 1,644 supplement and 228 extension frames.

\noindent\textbf{Visual coverage and coordinates.} There are 3,132 records with two reference photos, 160 with one and 34 without a reference photo. Rectangles use stored-image pixel coordinates $[x_0,y_0,x_1,y_1]$; display rotation does not alter this convention. Visibility is recorded per photo.

\noindent\textbf{Released geometry.}
The package contains role boxes in images, source scan identifiers, scan-to-record transforms, and available motion axes and pivots; the 3D grounding task obtains candidate geometry from the source scene graph.

\noindent\textbf{Participant proposals and box checks.}
During role assignment, SAM proposes a drawer or door missing from the source annotations, using the source-annotated handle as an anchor; Grounding DINO and SAM propose other participants. Masks from registered images are projected back to the scan, and candidate rectangles are fitted in the reference views. The Grounding Agent keeps a candidate only if Qwen3-VL-32B identifies a single participant tightly enclosed by the rectangle in two rounds with swapped view order and Qwen3-VL-8B or Qwen2.5-VL-7B~\cite{bai2025qwen25vl} agrees with this identification. Its geometric checks reject a drawer or door proposal enclosing the annotated handle of a different leaf, require a lid to be near horizontal, and check that a proposed cable connects to its plug.

\noindent\textbf{Review flags.} The Grounding Agent first reviews the full photo and then checks uncertain cases on enlarged views. A confirmed flag records acceptance of the reviewed rectangle or visibility decision. Across collections there are 16,395 role-view entries; role-box evaluation uses the 15,141 confirmed rectangles.

\noindent\textbf{Human and multi-agent review.}
Human annotators review each merged frame and either accept it or request corrections. Each released value records its review provenance.

\noindent\textbf{Task answer sets.} A query can accept more than one element. For each photo, the answer set records whether another visible element also satisfies the instruction. Of the 492 test photos, 45 admit an additional acceptable answer. The package contains 1,589 image tasks across all splits, of which 1,564 have usable answer rectangles. Its 489 scorable test queries comprise 443 Test A and 46 Test B queries. The frozen 2D grounding cohort contains 441 Test A and 46 Test B queries.

\begin{table}[t]
\centering\small
\setlength{\tabcolsep}{3pt}
\caption{\textbf{Instruction and image-grounding splits.} Scorable: 2D tasks with usable answer boxes; Frozen eval.: cohorts of the reported 2D grounding results.}
\label{tab:query-splits}
\begin{tabular}{|lrrrr|}
\Xhline{1.0pt}
\hdr & Queries & 2D tasks & Scorable & Frozen eval. \\
\hline
Train & 1,040 & 904 & 886 & --- \\
Val & 227 & 193 & 189 & 189 \\
Test A & 512 & 445 & 443 & 441 \\
Test B & 51 & 47 & 46 & 46 \\
Unassigned & 10 & 0 & 0 & --- \\
\hline
\end{tabular}
\end{table}

\noindent\textbf{Split provenance.}
The collection-level labels record provenance and are distinct from the instruction-level partition in Table~\ref{tab:query-splits}. Frozen grounding training and evaluation records follow the instruction partition; within each modality, the scene sets of the splits are pairwise disjoint. The training, validation, Test A and Test B splits span 133, 26, 56 and seven scenes, respectively; the ten unassigned instructions come from four scenes. Function prediction uses the release's 31 categories, 27 of which occur in the core set.

\noindent\textbf{Functional-candidate subsets.}
The 3D Multi. subset contains queries with more than one distinct element in the same function--target group. Sibling further requires an instruction with a position or state cue and at least one non-answer control; each such distractor differs from the answer in its row, column, mounting face or state. The pooled denominators are 563 overall, 399 Multi. and 288 Sibling. For every model, the evaluator uses the same query IDs and subset assignments.

\section{Implementation and Evaluation Protocol}
\label{sec:protocol-details}

\subsection{Grounding protocols}

\paragraph{Training configuration.}
We train \ours grounding models from Qwen3-VL-8B-Instruct with two SFT epochs, learning rate $10^{-4}$, gradient accumulation of eight examples, and rank-16 LoRA. The 2D adapters use scaling 32 and dropout 0.05. Only assistant outputs receive supervision; we average token losses separately for the intermediate description and final answer, then combine the two means with equal weight. The 3D frame codec preserves every field, value, entity identifier, and order while removing repeated formatting; decoding recovers the original annotation block. The longest 3D training target has 1,970 tokens, within the 2,048-token generation budget.

GRPO starts from the SFT adapter of the same seed. It uses a learning rate $10^{-5}$, 300 steps, eight sampled completions per instruction, gradient accumulation of two, sampling temperature 1, and no KL penalty ($\beta=0$). We use Dr.~GRPO normalization without dividing rewards by their within-group standard deviation. The reward is the task score plus $0.1$ times output-format correctness. The default format reward checks the outer tags and whether the answer is parseable. The 2D completion budget is 4,096 tokens. Training repetitions use seeds 0, 1 and 2.

\paragraph{Prompt and decoding boundaries.}
In-context inference is greedy and permits 128 generated tokens. Annotation-assisted in-context inference exposes candidate structure, but does not mark the query answer. The No layer baseline has an empty intermediate description during supervised training.

\paragraph{Data and input settings.}
The \ours recipes use 879 image-grounding and 1,029 3D training queries; the baseline recipes use 904 and 950. For grounding, the OpenFunGraph-format layer lists each interactive element's function and affected object. The 2D and 3D experiments use scene-disjoint training, validation and test splits. All layers are evaluated on the same Test queries. In 2D, supervised grounding generates the intermediate annotation from the image, whereas annotation-assisted in-context inference receives candidate geometry and structure.

\paragraph{Grounding metrics.}
In 2D, prediction coordinates are converted to stored-image pixels. The resulting prediction rectangle is compared with every accepted answer rectangle; IoU of at least 0.5 with any answer is a success. Acc@0.25 uses the same rule at IoU $\geq0.25$. For mIoU, the maximum IoU over accepted answers is computed for each eligible query and then averaged over all eligible queries. Missing predictions are failures, and cases without an eligible answer rectangle are excluded. In 3D, node accuracy measures whether the predicted node is an accepted answer.

\paragraph{Grounding pooling and cohorts.}
All Test results are reported on pooled Test, the union of Test A and Test B. For each run, the two splits are combined with their per-metric query counts as weights, which is equivalent to scoring the concatenated queries; means and sample SDs are then taken across repeated runs. Pooled Test contains 487 image queries (441 Test A and 46 Test B) and 563 scene-graph queries (512 Test A and 51 Test B). Arrows in the grounding tables give differences from the displayed OpenFunGraph scores.

\subsection{Function and affordance prediction protocol}
\label{sec:native-label-protocol}
\begin{figure*}[t]
\centering
\includegraphics[width=\textwidth]{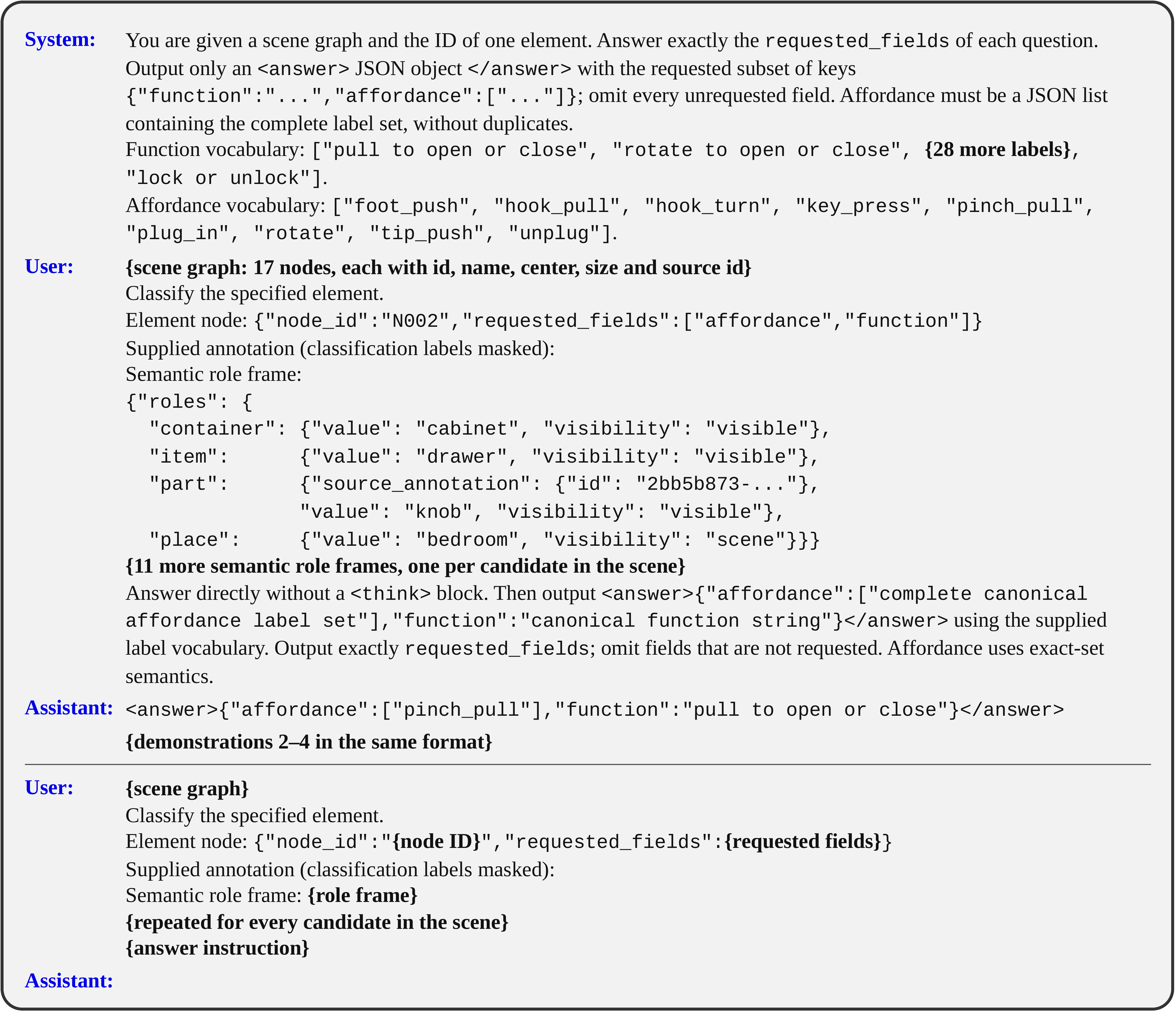}
\vspace{-1.6em}
\caption{\textbf{Four-shot FunFrame$^{*}$ prompt for 3D in-context function and affordance prediction} with Qwen3-VL-8B-Instruct, the setting of Table~\ref{tab:core-label-incontext}. Bold braces mark abbreviated or query-specific content. Each candidate in the scene receives one semantic role frame with function and affordance masked; full \ours adds State and Context. The model completes the last assistant turn.}
\label{fig:icl-io}
\end{figure*}

\paragraph{Targets and cohorts.}
All annotation layers for function and affordance prediction use the same frozen data exports of the released annotations, with 31 function categories, including 27 in the core set. The affordance target is the complete ground-truth set for an example, drawn from nine native labels: \texttt{foot\_push}, \texttt{hook\_pull}, \texttt{hook\_turn}, \texttt{key\_press}, \texttt{pinch\_pull}, \texttt{plug\_in}, \texttt{rotate}, \texttt{tip\_push}, and \texttt{unplug}. Affordance targets must come from ground-truth or official source annotations; descriptive affordance strings are not native targets. Each example requests only fields with known ground truth; when a function or affordance field is missing, that field is omitted from supervision and the example is excluded from that task's evaluation denominator. Eligible 2D examples require a reference photo and a confirmed, finite, in-bounds actor box; 3D examples require exact source-native geometry. Within each modality, layers share scene-disjoint training, validation and test partitions, ordered sample IDs, targets, and known-field masks. The pooled Test cohort contains 1,467 image views in 2D, with 1,405 function-known, 1,318 affordance-known and 1,256 joint-known examples, and 704 records in 3D, with 704 function-known and 697 affordance-known and joint-known examples. These evaluation cohorts are separate from the packaged image-grounding tasks and the frozen grounding evaluation cohorts.

\paragraph{Inputs and structured outputs.}
For function and affordance prediction, the given element (the actor) is identified by an element box in 2D or a scene-node identifier in 3D. The 2D training input is an RGB image and the given element box, with coordinates normalized to $[0,1000]$. The 3D input contains the common measured scene geometry, the given node, and the evaluated layer's masked scene annotations. The five 2D layers are No layer, Element boxes, SceneFun3D-style annotations, OpenFunGraph-format pairwise functional relations, and \ours (FunFrame$^{*}$ or the full layer); 3D uses the same layers except Element boxes. Using the frozen annotations for this task, the pairwise layer encodes pairwise relations between the actor and its present non-place participants. During supervised training, the FunFrame$^{*}$ target output contains the \emph{Semantic role frame} inside \texttt{<think>}, and the full \ours output adds \emph{State} and \emph{Context}. This is followed by \texttt{<answer>} JSON containing the requested \texttt{function} string and/or \texttt{affordance} list. Other layers use their respective intermediate representations; No layer uses an empty intermediate block.

\paragraph{In-context inference.}
Frozen Qwen3-VL-8B-Instruct and Qwen3-VL-32B-Instruct use zero or four demonstrations and greedy decoding with a 128-token answer budget. Four-shot baseline entries are means over three runs, and FunFrame$^{*}$ four-shot entries are single runs. The 2D input supplies the image, actor box, and the evaluated annotation layer; 3D supplies the scene graph, actor node, and the evaluated layer. We recursively mask function, affordance, motion, and rule-derived motion parameters in the query annotations for every candidate. Measured physical pivots, semantic roles and, in layers that include them, current states and spatial context remain available. Demonstrations and predictions use direct \texttt{<answer>} JSON. Context caps are 73,728 tokens in 2D and 98,304 in 3D, shared across layers and model sizes within each modality.

\paragraph{Prompt format.}
Figure~\ref{fig:icl-io} shows a four-shot FunFrame$^{*}$ prompt from Table~\ref{tab:core-label-incontext}; full \ours prompts (Table~\ref{tab:role-state-context-ablation}) add State and Context to each candidate. The system message states the task, the function and affordance vocabularies and the output format. Each demonstration and query then gives the scene graph in 3D or the image in 2D, the element node or box to classify and, except for No layer, the masked annotations of all candidates annotated in that scene (3D) or image (2D). Demonstrations come from training scenes and end with their reference answers. Demonstrations let the model map role frames to labels: with Qwen3-VL-8B-Instruct, FunFrame$^{*}$ raises 3D function accuracy from 16.1\% without demonstrations to 93.2\% with four, versus 13.4\% and 50.5\% for OpenFunGraph-format relations.

\paragraph{SFT and GRPO.}
All annotation layers for this task are fitted from Qwen3-VL-8B-Instruct with seeds 0, 1, and 2. SFT uses two epochs, learning rate $10^{-4}$, accumulation of eight single-example microbatches, and LoRA rank 16, scaling 32, and dropout 0.05. Assistant-only supervision gives equal weight to the mean intermediate-token and mean answer-token losses. The total sequence/completion budgets are 16,384/4,096 tokens in 2D and 49,152/2,048 in 3D. GRPO starts from the final SFT adapter of the same layer and seed. GRPO uses 300 updates, learning rate $10^{-5}$, eight completions per prompt, temperature 1, $\beta=0$, and Dr.~GRPO without reward standard-deviation scaling. The 2D microbatch/accumulation sizes are 8/2; 3D uses 1/16 with generation batch size 8. The task reward averages exact function correctness and per-example affordance-set F1 over the known fields, then adds $0.1$ for correct output format.

\paragraph{Metrics and aggregation.}
Tables~\ref{tab:core-label-incontext} and~\ref{tab:core-label-training} report function accuracy and macro-F1, together with affordance micro-F1 and exact-set accuracy. Function macro-F1 averages per-class F1 scores over classes with reference support in the evaluated cohort; affordance micro-F1 pools label-level true positives, false positives, and false negatives. Exact-set accuracy requires the predicted affordance set to equal the complete reference set. Function and affordance metrics use their respective known-ground-truth denominators. Missing or invalid predictions remain errors for the requested known-ground-truth tasks. For each run, Test A/B predictions are pooled before recomputing all metrics, including F1. Repeated-run entries report the mean and sample standard deviation across the three training seeds or three four-shot runs. Zero-shot and FunFrame$^{*}$ four-shot results come from one run each.

\begin{table*}[p]
\centering\small
\setlength{\tabcolsep}{2.5pt}
\renewcommand{\arraystretch}{1.10}
\newcommand{\ffnum}[3]{\makebox[4.8em][l]{\makebox[1.9em][r]{#1}\ensuremath{^{\textcolor{gaingreen}{\scriptscriptstyle\boldsymbol{#3}}}_{\textcolor{gray}{#2}}}}}
\newcommand{\ffplain}[1]{\ffnum{#1}{}{}}
\renewcommand{\msd}[2]{\ffnum{#1}{\pm#2}{}}
\caption{\textbf{Grounding with supplied annotations} using frozen Qwen3-VL on pooled Test (\S\ref{sec:sg3d-icl}). Scores are percentages (mIoU $\times100$); $\pm$ is sample SD over three four-shot runs. Bold marks FunFrame$^{*}$; arrows show differences from OpenFunGraph with the same model and shots (pp; zero omitted). $^{*}$ and --- follow Table~\ref{tab:core-label-incontext}; $\dagger$ denotes OpenFunGraph-format relations built from our grounding annotations.}
\label{tab:core-incontext}
\begin{tabular}{|l|r<{\hspace{3pt}}>{\centering\arraybackslash}p{2.8em}||ccc|ccc|}
\Xhline{1.0pt}
\hdr & & & \multicolumn{3}{c|}{2D box grounding} & \multicolumn{3}{c|}{3D node accuracy} \\
\hdr \multirow{-2}{*}{Level} & \multirow{-2}{*}{Benchmark} & \multirow{-2}{*}{Shots} & Acc@0.25 & Acc@0.5 & mIoU & Overall & Multi. & Sibling \\
\hhline{|=|==||===|===|}
\multicolumn{9}{|l|}{\textit{Qwen3-VL-8B-Instruct}} \\
\hline
\multirow{2}{*}{---} & \multirow{2}{*}{No layer} & 0 & \ffplain{13.6} & \ffplain{5.5} & \ffplain{9.9} & \ffplain{0.7} & \ffplain{0.0} & \ffplain{0.0} \\
 & & 4 & \msd{29.4}{0.7} & \msd{11.1}{0.2} & \msd{17.0}{0.5} & \msd{4.3}{0.5} & \msd{3.0}{0.4} & \msd{3.1}{0.6}  \\
\hline
\multirow{4}{*}{Object} & \multirow{2}{*}{Element boxes} & 0 & \ffplain{48.9} & \ffplain{42.9} & \ffplain{42.8} & \makebox[4.8em]{---} & \makebox[4.8em]{---} & \makebox[4.8em]{---} \\
 & & 4 & \msd{56.9}{0.4} & \msd{48.7}{0.4} & \msd{49.6}{0.3} & \makebox[4.8em]{---} & \makebox[4.8em]{---} & \makebox[4.8em]{---} \\
\cline{2-9}
 & \multirow{2}{*}{SceneFun3D} & 0 & \ffplain{49.7} & \ffplain{43.3} & \ffplain{42.7} & \ffplain{3.4} & \ffplain{2.3} & \ffplain{1.4} \\
 & & 4 & \msd{56.2}{0.8} & \msd{47.6}{0.7} & \msd{48.6}{0.5} & \msd{13.9}{0.5} & \msd{11.5}{1.1} & \msd{10.8}{0.7}  \\
\hline
\multirow{2}{*}{Pairwise} & \multirow{2}{*}{OpenFunGraph$^{\dagger}$} & 0 & \ffplain{50.3} & \ffplain{43.1} & \ffplain{43.0} & \ffplain{21.1} & \ffplain{14.8} & \ffplain{8.7} \\
 & & 4 & \msd{56.1}{0.6} & \msd{47.7}{1.0} & \msd{48.5}{0.7} & \msd{30.8}{1.7} & \msd{21.9}{1.9} & \msd{17.2}{1.4}  \\
\hline
\multirow{2}{*}{Frame} & \multirow{2}{*}{\textbf{FunFrame}$^{*}$} & 0 & \ffnum{\textbf{59.8}}{}{\uparrow9.5} & \ffnum{\textbf{59.3}}{}{\uparrow16.2} & \ffnum{\textbf{59.1}}{}{\uparrow16.1} & \ffnum{\textbf{27.4}}{}{\uparrow6.3} & \ffnum{\textbf{18.5}}{}{\uparrow3.7} & \ffnum{\textbf{13.5}}{}{\uparrow4.8} \\
 & & 4 & \ffnum{\textbf{66.8}}{\pm1.0}{\uparrow10.7} & \ffnum{\textbf{66.5}}{\pm0.9}{\uparrow18.8} & \ffnum{\textbf{66.6}}{\pm0.9}{\uparrow18.1} & \ffnum{\textbf{38.0}}{\pm0.4}{\uparrow7.2} & \ffnum{\textbf{25.6}}{\pm0.3}{\uparrow3.7} & \ffnum{\textbf{20.7}}{\pm1.1}{\uparrow3.5} \\
\hhline{|=|==||===|===|}
\multicolumn{9}{|l|}{\textit{Qwen3-VL-32B-Instruct}} \\
\hline
\multirow{2}{*}{---} & \multirow{2}{*}{No layer} & 0 & \ffplain{14.2} & \ffplain{8.8} & \ffplain{10.8} & \ffplain{2.0} & \ffplain{1.0} & \ffplain{0.0} \\
 & & 4 & \msd{28.1}{0.8} & \msd{15.1}{0.5} & \msd{17.7}{0.5} & \msd{14.6}{1.0} & \msd{13.7}{1.0} & \msd{12.5}{0.7}  \\
\hline
\multirow{4}{*}{Object} & \multirow{2}{*}{Element boxes} & 0 & \ffplain{66.3} & \ffplain{56.9} & \ffplain{56.9} & \makebox[4.8em]{---} & \makebox[4.8em]{---} & \makebox[4.8em]{---} \\
 & & 4 & \msd{67.1}{1.0} & \msd{57.8}{0.9} & \msd{57.8}{1.0} & \makebox[4.8em]{---} & \makebox[4.8em]{---} & \makebox[4.8em]{---} \\
\cline{2-9}
 & \multirow{2}{*}{SceneFun3D} & 0 & \ffplain{66.5} & \ffplain{57.3} & \ffplain{57.2} & \ffplain{10.5} & \ffplain{11.3} & \ffplain{9.4} \\
 & & 4 & \msd{67.0}{0.5} & \msd{57.6}{0.7} & \msd{57.6}{0.6} & \msd{24.3}{1.3} & \msd{19.5}{1.1} & \msd{16.4}{1.6}  \\
\hline
\multirow{2}{*}{Pairwise} & \multirow{2}{*}{OpenFunGraph$^{\dagger}$} & 0 & \ffplain{70.0} & \ffplain{60.0} & \ffplain{59.7} & \ffplain{32.5} & \ffplain{25.1} & \ffplain{19.8} \\
 & & 4 & \msd{66.5}{1.4} & \msd{57.6}{1.3} & \msd{57.4}{1.2} & \msd{35.1}{1.0} & \msd{25.5}{0.6} & \msd{20.3}{1.3}  \\
\hline
\multirow{2}{*}{Frame} & \multirow{2}{*}{\textbf{FunFrame}$^{*}$} & 0 & \ffnum{\textbf{81.3}}{}{\uparrow11.3} & \ffnum{\textbf{80.7}}{}{\uparrow20.7} & \ffnum{\textbf{80.8}}{}{\uparrow21.1} & \ffnum{\textbf{40.7}}{}{\uparrow8.2} & \ffnum{\textbf{30.3}}{}{\uparrow5.2} & \ffnum{\textbf{23.6}}{}{\uparrow3.8} \\
 & & 4 & \ffnum{\textbf{77.3}}{\pm0.9}{\uparrow10.8} & \ffnum{\textbf{76.8}}{\pm0.9}{\uparrow19.2} & \ffnum{\textbf{77.0}}{\pm0.8}{\uparrow19.6} & \ffnum{\textbf{43.1}}{\pm0.3}{\uparrow8.0} & \ffnum{\textbf{29.9}}{\pm0.6}{\uparrow4.4} & \ffnum{\textbf{23.5}}{\pm1.1}{\uparrow3.2} \\
\hline\end{tabular}\end{table*}

\begin{table*}[p]
\centering\small
\setlength{\tabcolsep}{2.5pt}
\renewcommand{\arraystretch}{1.10}
\newcommand{\ffnum}[3]{\makebox[4.8em][l]{\makebox[1.9em][r]{#1}\ensuremath{^{\textcolor{gaingreen}{\scriptscriptstyle\boldsymbol{#3}}}_{\textcolor{gray}{#2}}}}}
\newcommand{\ffplain}[1]{\ffnum{#1}{}{}}
\renewcommand{\msd}[2]{\ffnum{#1}{\pm#2}{}}
\caption{\textbf{Grounding after SFT and GRPO} with Qwen3-VL-8B on pooled Test (\S\ref{sec:sg3d-train}). Scores are percentages (mIoU $\times100$); $\pm$ is sample SD over three seeds. Bold marks FunFrame$^{*}$; arrows show differences from OpenFunGraph at the same stage (pp; zero omitted). $^{*}$ and --- follow Table~\ref{tab:core-label-incontext}; $\dagger$ denotes OpenFunGraph-format relations built from our grounding annotations.}
\label{tab:core-training}
\begin{tabular}{|l|rc||ccc|ccc|}
\Xhline{1.0pt}
\hdr & & & \multicolumn{3}{c|}{2D box grounding} & \multicolumn{3}{c|}{3D node accuracy} \\
\hdr \multirow{-2}{*}{Level} & \multirow{-2}{*}{Benchmark} & \multirow{-2}{*}{Stage} & Acc@0.25 & Acc@0.5 & mIoU & Overall & Multi. & Sibling \\
\hhline{|=|==||===|===|}
\multirow{2}{*}{---} & \multirow{2}{*}{No layer} & SFT & \msd{72.7}{1.0} & \msd{57.5}{1.1} & \msd{48.3}{1.2} & \msd{30.4}{1.3} & \msd{24.5}{1.8} & \msd{24.2}{1.8}  \\
 & & +GRPO & \msd{74.9}{0.1} & \msd{59.5}{0.7} & \msd{49.7}{0.1} & \msd{32.0}{2.5} & \msd{25.4}{3.3} & \msd{24.8}{3.4}  \\
\hline
\multirow{4}{*}{Object} & \multirow{2}{*}{Element boxes} & SFT & \msd{68.9}{2.0} & \msd{54.8}{0.6} & \msd{45.7}{1.1} & \makebox[4.8em]{---} & \makebox[4.8em]{---} & \makebox[4.8em]{---} \\
 & & +GRPO & \msd{70.4}{0.7} & \msd{54.9}{0.6} & \msd{47.2}{0.3} & \makebox[4.8em]{---} & \makebox[4.8em]{---} & \makebox[4.8em]{---} \\
\cline{2-9}
 & \multirow{2}{*}{SceneFun3D} & SFT & \msd{68.3}{0.1} & \msd{52.4}{0.4} & \msd{44.9}{0.4} & \msd{32.1}{0.6} & \msd{24.1}{1.0} & \msd{18.9}{0.5}  \\
 & & +GRPO & \msd{70.9}{0.9} & \msd{55.0}{0.8} & \msd{47.0}{0.5} & \msd{34.8}{0.1} & \msd{28.2}{0.6} & \msd{25.1}{0.2}  \\
\hline
\multirow{2}{*}{Pairwise} & \multirow{2}{*}{OpenFunGraph$^{\dagger}$} & SFT & \msd{69.5}{1.0} & \msd{53.6}{0.5} & \msd{45.5}{0.3} & \msd{32.1}{0.6} & \msd{22.6}{0.6} & \msd{16.9}{1.6}  \\
 & & +GRPO & \msd{70.6}{1.3} & \msd{55.4}{1.1} & \msd{47.1}{0.7} & \msd{32.9}{0.4} & \msd{23.1}{0.1} & \msd{17.7}{0.6}  \\
\hline
\multirow{2}{*}{Frame} & \multirow{2}{*}{\textbf{FunFrame}$^{*}$} & SFT & \ffnum{\textbf{69.5}}{\pm1.2}{} & \ffnum{\textbf{53.3}}{\pm1.3}{\textcolor{black}{\downarrow0.3}} & \ffnum{\textbf{46.3}}{\pm0.8}{\uparrow0.8} & \ffnum{\textbf{40.9}}{\pm0.7}{\uparrow8.8} & \ffnum{\textbf{27.2}}{\pm1.2}{\uparrow4.6} & \ffnum{\textbf{20.1}}{\pm1.8}{\uparrow3.2} \\
& & +GRPO & \ffnum{\textbf{69.7}}{\pm1.7}{\textcolor{black}{\downarrow0.9}} & \ffnum{\textbf{54.0}}{\pm1.4}{\textcolor{black}{\downarrow1.4}} & \ffnum{\textbf{46.9}}{\pm1.2}{\textcolor{black}{\downarrow0.2}} & \ffnum{\textbf{41.4}}{\pm0.7}{\uparrow8.5} & \ffnum{\textbf{27.9}}{\pm1.2}{\uparrow4.8} & \ffnum{\textbf{21.3}}{\pm0.2}{\uparrow3.6} \\
\hline\end{tabular}\end{table*}

\begin{table*}[t]
\centering\small
\setlength{\tabcolsep}{1.4pt}
\renewcommand{\arraystretch}{1.10}
\newcommand{\clnum}[3]{\ensuremath{\mathop{\mbox{#1}}\limits^{\scriptscriptstyle\textcolor{gaingreen}{\boldsymbol{#3}}}_{\scriptstyle\textcolor{gray}{#2}}}}
\newcommand{\clpair}[2]{\makebox[5.0em]{#1\,/\,#2}}
\newcommand{\clna}{\makebox[5.0em]{---}}
\caption{\textbf{Function and affordance prediction after SFT and GRPO} with Qwen3-VL-8B on pooled Test (\S\ref{sec:vtask-function}). Cells give SFT / GRPO means over three seeds, with sample SD below. Bold marks FunFrame$^{*}$; arrows show differences from OpenFunGraph at the same stage (pp; zero omitted). $^{*}$, $\dagger$ and --- follow Table~\ref{tab:core-label-incontext}.}
\label{tab:core-label-training}
\begin{tabular}{|l|r||cccc|cccc|}
\Xhline{1.0pt}
\hdr & & \multicolumn{4}{c|}{2D (element box)} & \multicolumn{4}{c|}{3D (scene node)} \\
\hdr & & \multicolumn{2}{c}{Function} & \multicolumn{2}{c|}{Affordance} & \multicolumn{2}{c}{Function} & \multicolumn{2}{c|}{Affordance} \\
\hdr \multirow{-3}{*}{Level} & \multirow{-3}{*}{Benchmark} & Acc. & Macro-F1 & Micro-F1 & Exact-set & Acc. & Macro-F1 & Micro-F1 & Exact-set \\
\hhline{|=|=||====|====|}
\multicolumn{10}{|l|}{\textit{Qwen3-VL-8B}\quad Each cell: SFT / GRPO} \\
\hline
--- & No layer & \clpair{\clnum{91.1}{\pm0.6}{}}{\clnum{91.0}{\pm1.8}{}} & \clpair{\clnum{41.9}{\pm2.0}{}}{\clnum{45.1}{\pm1.6}{}} & \clpair{\clnum{85.0}{\pm0.4}{}}{\clnum{85.0}{\pm1.3}{}} & \clpair{\clnum{82.9}{\pm0.1}{}}{\clnum{82.2}{\pm1.0}{}} & \clpair{\clnum{80.1}{\pm1.3}{}}{\clnum{80.4}{\pm2.0}{}} & \clpair{\clnum{25.1}{\pm1.1}{}}{\clnum{24.8}{\pm2.7}{}} & \clpair{\clnum{72.8}{\pm2.9}{}}{\clnum{74.1}{\pm1.8}{}} & \clpair{\clnum{70.9}{\pm2.8}{}}{\clnum{72.0}{\pm1.5}{}} \\
\hline
\multirow{2}{*}{Object} & Element boxes & \clpair{\clnum{90.7}{\pm1.9}{}}{\clnum{91.3}{\pm2.0}{}} & \clpair{\clnum{44.4}{\pm2.6}{}}{\clnum{45.9}{\pm2.1}{}} & \clpair{\clnum{84.2}{\pm1.5}{}}{\clnum{84.7}{\pm0.7}{}} & \clpair{\clnum{81.7}{\pm1.0}{}}{\clnum{81.7}{\pm0.6}{}} & \clna & \clna & \clna & \clna \\
\cline{2-10}
 & SceneFun3D & \clpair{\clnum{90.4}{\pm0.5}{}}{\clnum{89.8}{\pm0.1}{}} & \clpair{\clnum{48.1}{\pm0.3}{}}{\clnum{46.2}{\pm1.7}{}} & \clpair{\clnum{84.0}{\pm0.4}{}}{\clnum{82.3}{\pm1.0}{}} & \clpair{\clnum{81.2}{\pm0.5}{}}{\clnum{79.1}{\pm1.1}{}} & \clpair{\clnum{79.0}{\pm0.8}{}}{\clnum{80.4}{\pm0.9}{}} & \clpair{\clnum{27.8}{\pm2.0}{}}{\clnum{29.5}{\pm1.7}{}} & \clpair{\clnum{73.5}{\pm0.6}{}}{\clnum{73.9}{\pm0.8}{}} & \clpair{\clnum{72.2}{\pm0.8}{}}{\clnum{72.3}{\pm0.8}{}} \\
\hline
Pairwise & OpenFunGraph$^{\dagger}$ & \clpair{\clnum{89.3}{\pm0.7}{}}{\clnum{89.8}{\pm0.8}{}} & \clpair{\clnum{39.7}{\pm0.6}{}}{\clnum{40.5}{\pm0.8}{}} & \clpair{\clnum{85.3}{\pm0.9}{}}{\clnum{85.5}{\pm0.8}{}} & \clpair{\clnum{81.6}{\pm1.2}{}}{\clnum{82.2}{\pm1.0}{}} & \clpair{\clnum{87.6}{\pm1.6}{}}{\clnum{90.0}{\pm1.1}{}} & \clpair{\clnum{33.3}{\pm4.2}{}}{\clnum{36.0}{\pm2.4}{}} & \clpair{\clnum{86.0}{\pm1.3}{}}{\clnum{88.1}{\pm1.4}{}} & \clpair{\clnum{82.7}{\pm1.4}{}}{\clnum{85.0}{\pm1.3}{}} \\
\hline
Frame & \textbf{FunFrame}$^{*}$ & \clpair{\clnum{\textbf{92.1}}{\pm0.7}{\uparrow2.8}}{\clnum{\textbf{92.3}}{\pm0.4}{\uparrow2.5}} & \clpair{\clnum{\textbf{45.8}}{\pm1.5}{\uparrow6.1}}{\clnum{\textbf{44.8}}{\pm0.8}{\uparrow4.3}} & \clpair{\clnum{\textbf{85.1}}{\pm0.9}{\textcolor{black}{\downarrow0.2}}}{\clnum{\textbf{85.1}}{\pm0.5}{\textcolor{black}{\downarrow0.3}}} & \clpair{\clnum{\textbf{81.9}}{\pm0.7}{\uparrow0.3}}{\clnum{\textbf{82.0}}{\pm0.4}{\textcolor{black}{\downarrow0.3}}} & \clpair{\clnum{\textbf{94.3}}{\pm0.5}{\uparrow6.7}}{\clnum{\textbf{96.1}}{\pm0.6}{\uparrow6.1}} & \clpair{\clnum{\textbf{43.9}}{\pm1.5}{\uparrow10.6}}{\clnum{\textbf{48.7}}{\pm1.1}{\uparrow12.6}} & \clpair{\clnum{\textbf{88.6}}{\pm1.2}{\uparrow2.6}}{\clnum{\textbf{88.7}}{\pm0.3}{\uparrow0.6}} & \clpair{\clnum{\textbf{85.3}}{\pm1.0}{\uparrow2.5}}{\clnum{\textbf{85.7}}{\pm0.5}{\uparrow0.7}} \\
\hline
\end{tabular}\end{table*}

\begin{table}[t]
\centering\small
\setlength{\tabcolsep}{3pt}
\renewcommand{\arraystretch}{1.10}
\newcommand{\scnum}[2]{\ensuremath{\mathop{\mbox{#1}}\limits_{\scriptstyle\textcolor{gray}{\pm#2}}}}
\newcommand{\scpair}[4]{\makebox[5.2em]{\scnum{#1}{#2}\,/\,\scnum{#3}{#4}}}
\caption{\textbf{Adding State and Context after SFT and GRPO} with Qwen3-VL-8B on pooled Test. Cells give SFT / GRPO means over three seeds, with sample SD below; scores are percentages. FunFrame adds State and Context to FunFrame$^{*}$; the OpenFunGraph$^{\dagger}$ and FunFrame$^{*}$ values repeat Tables~\ref{tab:core-training} and~\ref{tab:core-label-training}, whose $^{*}$ and $\dagger$ apply.}
\label{tab:state-context-training}
\begin{tabular}{|l|ccc|}
\Xhline{1.0pt}
\hdr Metric & OpenFunGraph$^{\dagger}$ & \textbf{FunFrame}$^{*}$ & \textbf{FunFrame} \\
\hhline{|=|===|}
\multicolumn{4}{|l|}{\textit{2D instruction grounding (box)}} \\
\hline
Acc@0.25 & \scpair{69.5}{1.0}{70.6}{1.3} & \scpair{\textbf{69.5}}{1.2}{\textbf{69.7}}{1.7} & \scpair{\textbf{69.0}}{1.8}{\textbf{70.9}}{0.2} \\
Acc@0.5 & \scpair{53.6}{0.5}{55.4}{1.1} & \scpair{\textbf{53.3}}{1.3}{\textbf{54.0}}{1.4} & \scpair{\textbf{53.3}}{0.9}{\textbf{55.4}}{0.7} \\
mIoU & \scpair{45.5}{0.3}{47.1}{0.7} & \scpair{\textbf{46.3}}{0.8}{\textbf{46.9}}{1.2} & \scpair{\textbf{45.9}}{1.2}{\textbf{47.5}}{0.3} \\
\hline
\multicolumn{4}{|l|}{\textit{3D instruction grounding (node accuracy)}} \\
\hline
Overall & \scpair{32.1}{0.6}{32.9}{0.4} & \scpair{\textbf{40.9}}{0.7}{\textbf{41.4}}{0.7} & \scpair{\textbf{57.5}}{1.6}{\textbf{62.2}}{2.3} \\
Multi. & \scpair{22.6}{0.6}{23.1}{0.1} & \scpair{\textbf{27.2}}{1.2}{\textbf{27.9}}{1.2} & \scpair{\textbf{51.7}}{2.3}{\textbf{57.4}}{2.6} \\
Sibling & \scpair{16.9}{1.6}{17.7}{0.6} & \scpair{\textbf{20.1}}{1.8}{\textbf{21.3}}{0.2} & \scpair{\textbf{54.1}}{3.4}{\textbf{61.5}}{3.4} \\
\hline
\multicolumn{4}{|l|}{\textit{3D function prediction}} \\
\hline
Acc. & \scpair{87.6}{1.6}{90.0}{1.1} & \scpair{\textbf{94.3}}{0.5}{\textbf{96.1}}{0.6} & \scpair{\textbf{93.4}}{0.2}{\textbf{93.6}}{0.8} \\
Macro-F1 & \scpair{33.3}{4.2}{36.0}{2.4} & \scpair{\textbf{43.9}}{1.5}{\textbf{48.7}}{1.1} & \scpair{\textbf{41.7}}{1.1}{\textbf{43.3}}{3.0} \\
\hline
\multicolumn{4}{|l|}{\textit{3D affordance prediction}} \\
\hline
Micro-F1 & \scpair{86.0}{1.3}{88.1}{1.4} & \scpair{\textbf{88.6}}{1.2}{\textbf{88.7}}{0.3} & \scpair{\textbf{89.0}}{0.8}{\textbf{88.3}}{2.0} \\
Exact-set & \scpair{82.7}{1.4}{85.0}{1.3} & \scpair{\textbf{85.3}}{1.0}{\textbf{85.7}}{0.5} & \scpair{\textbf{85.3}}{0.6}{\textbf{85.2}}{1.7} \\
\hline
\end{tabular}
\end{table}

\section{Additional Quantitative Results}
\label{sec:results-details}

\subsection{Grounding Results}
\label{sec:grounding-results}
\paragraph{Grounding with supplied annotations.}
FunFrame$^{*}$ exceeds OpenFunGraph-format relations on all six grounding metrics with both model sizes, with and without demonstrations (Table~\ref{tab:core-incontext}). With Qwen3-VL-32B and four demonstrations, it reaches 76.8\% Acc@0.5 in 2D and 43.1\% node accuracy in 3D, versus 57.6\% and 35.1\%. Adding State and Context raises four-shot Sibling accuracy from 23.5\% to 55.3\% with the 32B model (Table~\ref{tab:state-context-icl-grounding}).

\paragraph{Grounding after training.}
After SFT and after GRPO, FunFrame$^{*}$ exceeds OpenFunGraph-format relations on all three 3D metrics, \eg, 40.9\% versus 32.1\% Overall after SFT (Table~\ref{tab:core-training}).

\begin{table}[t]
\centering\small
\setlength{\tabcolsep}{3pt}
\renewcommand{\arraystretch}{1.10}
\setlength{\extrarowheight}{2.45pt}
\caption{\textbf{Adding State and Context in four-shot instruction grounding} with frozen Qwen3-VL on pooled Test. Cells give 8B / 32B means with sample SD below (three runs per model). $^{*}$ and $\dagger$ follow Table~\ref{tab:core-incontext}.}
\label{tab:state-context-icl-grounding}
\newcommand{\scnum}[2]{\ensuremath{\mathop{\mbox{#1}}\limits_{\scriptstyle\textcolor{gray}{\pm#2}}}}
\newcommand{\scpair}[4]{\makebox[5.2em]{\scnum{#1}{#2}\,/\,\scnum{#3}{#4}}}
\begin{tabular}{|l|ccc|}
\Xhline{1.0pt}
\hdr Metric & OpenFunGraph$^{\dagger}$ & \textbf{FunFrame}$^{*}$ & \textbf{FunFrame} \\
\hhline{|=|===|}
\multicolumn{4}{|l|}{\textit{2D instruction grounding (box)}} \\
\hline
Acc@0.25 & \scpair{56.1}{0.6}{66.5}{1.4} & \scpair{\textbf{66.8}}{1.0}{\textbf{77.3}}{0.9} & \scpair{\textbf{69.7}}{1.1}{\textbf{83.4}}{0.9} \\
Acc@0.5 & \scpair{47.7}{1.0}{57.6}{1.3} & \scpair{\textbf{66.5}}{0.9}{\textbf{76.8}}{0.9} & \scpair{\textbf{69.4}}{1.1}{\textbf{83.1}}{1.0} \\
mIoU & \scpair{48.5}{0.7}{57.4}{1.2} & \scpair{\textbf{66.6}}{0.9}{\textbf{77.0}}{0.8} & \scpair{\textbf{69.5}}{1.1}{\textbf{83.2}}{1.0} \\
\hline
\multicolumn{4}{|l|}{\textit{3D instruction grounding (node accuracy)}} \\
\hline
Overall & \scpair{30.8}{1.7}{35.1}{1.0} & \scpair{\textbf{38.0}}{0.4}{\textbf{43.1}}{0.3} & \scpair{\textbf{45.5}}{1.2}{\textbf{60.7}}{1.1} \\
Multi. & \scpair{21.9}{1.9}{25.5}{0.6} & \scpair{\textbf{25.6}}{0.3}{\textbf{29.9}}{0.6} & \scpair{\textbf{35.1}}{1.8}{\textbf{52.9}}{1.3} \\
Sibling & \scpair{17.2}{1.4}{20.3}{1.3} & \scpair{\textbf{20.7}}{1.1}{\textbf{23.5}}{1.1} & \scpair{\textbf{33.3}}{1.9}{\textbf{55.3}}{1.9} \\
\hline
\end{tabular}
\end{table}

\subsection{Function and Affordance Prediction}
\label{sec:native-label-results}
\paragraph{Prediction after training.}
FunFrame$^{*}$ exceeds every baseline layer on all four 3D metrics after SFT and after GRPO, \eg, 43.9\% 3D macro-F1 after SFT versus 33.3\% for OpenFunGraph-format relations (Table~\ref{tab:core-label-training}). In-context results are in Table~\ref{tab:core-label-incontext} (\S\ref{sec:vtask-function}), and the protocol is in Appendix~\ref{sec:native-label-protocol}.

\paragraph{Label distribution.}
\emph{Pull to open or close} accounts for 61.1\% of 2D and 68.2\% of 3D test function queries; we therefore also report macro-F1, which weights function categories equally.

\subsection{State and Context after Training}
\label{sec:state-context-training}
\paragraph{State and Context strengthen grounding.}
With Qwen3-VL-8B, adding State and Context to FunFrame$^{*}$ raises 3D node accuracy from 40.9\% to 57.5\% after SFT and from 41.4\% to 62.2\% after GRPO, and Sibling accuracy from 20.1\% to 54.1\% and from 21.3\% to 61.5\% (Table~\ref{tab:state-context-training}). Sibling controls share the answer's function and affected object and differ from it in position or state, which State and Context record.

\paragraph{Semantic roles drive function and affordance prediction.}
In 3D function and affordance prediction, both layers exceed OpenFunGraph-format relations on all four metrics after SFT and after GRPO, \eg, 43.9\% and 41.7\% versus 33.3\% macro-F1 after SFT, and FunFrame$^{*}$ is within 0.4 pp of the full layer or above it on every metric. The gain in function and affordance prediction thus comes from the semantic roles rather than from the additional State and Context information, which serves embodied grounding by singling out one control among similar ones.

\begingroup
\setlength{\intextsep}{9pt}
\subsection{Spatial Context Analysis}
\paragraph{Position-field ablation.}
Removing position fields lowers in-context 3D node accuracy for both model sizes, with and without demonstrations (Table~\ref{tab:position-incontext}); for Qwen3-VL-32B without demonstrations, it falls from 53.6\% to 41.6\%.

\begin{table}[!ht]
\centering\small
\caption{\textbf{Position-field ablation in 3D in-context grounding} with frozen Qwen3-VL (node accuracy on pooled Test). $k$ is the number of demonstrations; $k=0$ entries are single runs, and $k=4$ entries are mean $\pm$ sample SD over three runs.}
\label{tab:position-incontext}
\begin{tabular}{|llcc|}\Xhline{1.0pt}
\hdr Model & Benchmark & $k=0$ & $k=4$ \\
\hline
8B & FunFrame w/o position & \textbf{28.4} & \msd{\textbf{37.5}}{0.3} \\
8B & FunFrame & \textbf{33.7} & \msd{\textbf{45.5}}{1.2} \\
32B & FunFrame w/o position & \textbf{41.6} & \msd{\textbf{44.4}}{0.3} \\
32B & FunFrame & \textbf{53.6} & \msd{\textbf{60.7}}{1.1} \\
\hline\end{tabular}
\end{table}

\subsection{Real-Robot Component Localization}
\label{sec:real-robot-results}
Over 20 trials per instruction, the robot touches the target component in 48 of 60 trials with \ours role frames and in 24 of 60 with OpenFunGraph-format relations (Table~\ref{tab:real-robot}).

\begin{table}[!ht]
\centering\small
\setlength{\tabcolsep}{3pt}
\caption{\textbf{Real-robot component localization} (\S\ref{sec:real-robot}). Successful touches out of 20 trials per instruction.}
\label{tab:real-robot}
\begin{tabular}{|>{\raggedright\arraybackslash}p{0.52\columnwidth}|cc|}
\Xhline{1.0pt}
\hdr Instruction & OpenFunGraph & FunFrame \\
\hline
Find the fourth drawer's pull groove and touch it. & 0/20 & \textbf{13/20} \\
Find the phone's charger plug and touch it. & 10/20 & \textbf{17/20} \\
Find the heater's control knob and touch it. & 14/20 & \textbf{18/20} \\
\hline
Total & 24/60 & \textbf{48/60} \\
\hline
\end{tabular}
\end{table}

\endgroup

\end{document}